\documentclass[pmlr]{jmlr}
\usepackage[T1]{fontenc}
\usepackage{times,mathtools}
\graphicspath{{figures/}}
\hypersetup{urlcolor=blue,pdftitle={Source Alignment or Signal Strength? The Value of Side Information in Direction Estimation},pdfauthor={Anuar Aimoldin, Ayana Mussabayeva, Yankai Chen, Xue Liu}}
\newcommand{\plotcaption}[2][-10pt]{%
  \par\vspace{#1}\caption{#2}\vspace{-8pt}}
\newcommand{\E}{\mathbb E}
\newcommand{\Prb}{\mathbb P}
\newcommand{\R}{\mathbb R}
\newcommand{\Pois}{\operatorname{Pois}}
\newcommand{\Var}{\operatorname{Var}}
\newcommand{\ind}{\mathbf 1}
\newcommand{\reg}{\operatorname{Reg}}

\title[The Value of Side Information in Direction Estimation]{Source Alignment or Signal Strength?\\The Value of Side Information in Direction Estimation}
\author[Aimoldin, Mussabayeva, Chen, Liu]{%
  \centering
  \makebox[\linewidth]{\quad Anuar Aimoldin\hfill Ayana Mussabayeva\hfill
    Yankai Chen\hfill Xue Liu\quad}\\[4pt]
  \normalfont Mohamed bin Zayed University of Artificial Intelligence (MBZUAI)\\[1pt]
  \small\hypersetup{urlcolor=black}\href{mailto:anuar.aimoldin@mbzuai.ac.ae}{\texttt{anuar.aimoldin@mbzuai.ac.ae}}\endgraf}
\begin{document}
\maketitle
\thispagestyle{plain}

\begin{abstract}
A learner estimates a mean vector's direction from a noisy observation and a source direction of unknown accuracy. Which helps more, knowing the mean's length or its angle to the source? We score estimates by their expected cosine with the true direction. Our benchmark is the best score a learner given both numbers can guarantee. Minimax regret is the smallest worst-case shortfall from this benchmark.
Under isotropic Gaussian noise, a normalized James--Stein rule uses neither number yet matches the minimax regret rate for known length at every signal strength. Equal rates can hide large local gains. To compare the gains near the same mean, consider its component perpendicular to the source. When the squared length of this component can be estimated with vanishing relative error, knowing the angle is at least as valuable locally as knowing the length. The angle alone removes at least eight ninths of the leading local minimax regret incurred with neither number known. This bound is sharp.
The hardest neighborhood depends on which number is known. Consider all $d$-dimensional means with squared length at least $\kappa$ in noise units, where $\sqrt d\ll\kappa\ll d$. At this threshold the sample estimates length with vanishing relative error but estimates direction poorly. Knowing the length exactly still halves leading regret near the angle that is hardest when neither number is known. The peak then shifts to $90^\circ$, so leading worst-case regret falls by $8.1\%$. Knowing the angle reduces it by $89.1\%$.
\end{abstract}


\section{Introduction}\label{sec:intro}

A pretrained model and a small panel of people rate the same images. Such comparisons arise in image quality assessment \citep{hosu2020koniq}. We want to combine their scores to predict the population mean rating of each image. When they disagree, the model may misjudge people's preferences, or the panel may simply be too small.
Even a model that tracks the population means closely can agree poorly with a noisy panel. The same disagreement would cast more doubt on the model if we knew the panel was reliable.
More generally, when deciding how much weight to give an external source, \emph{would we gain more from knowing exactly how well it matches the target or from knowing exactly how reliable our own observations are?}

In transfer learning, knowing how well a source matches the target can yield faster rates \citep{Hanneke_2022,pmlr-v195-hanneke23c}. In our problem, even exact knowledge of panel reliability leaves the worst-case rate unchanged. We measure the value of each number by how much it narrows the gap to a learner who knows both.

For the image ratings, we measure performance by the Pearson correlation between predictions and population means across $d+1$ images. After centering, this is a cosine in $d$ dimensions. We therefore seek the direction of the centered population means $\mu$. The model gives a fixed unit direction $u$, the \emph{source}, and the panel gives a noisy estimate $X$ of $\mu$.

\begin{figure}[!t]
\centering
\includegraphics[width=\linewidth]{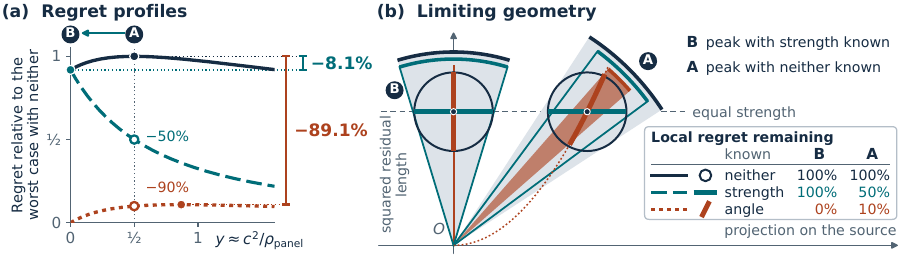}
\plotcaption[-10pt]{(a) For $\sqrt d\ll\kappa\ll d$, knowing the strength halves leading regret at the original peak A ($y=1/2$) but shifts the peak to B ($y=0$). Knowing the angle cuts peak regret by $89.1\%$. (b) Each column measures regret relative to knowing neither number at that target.}\label{fig:peaks}
\end{figure}

\begin{samepage}
\noindent We assume that before centering the panel averages have independent Gaussian errors of equal known variance. In orthonormal coordinates with unit noise variance, the observation and target are
\[
 X\sim\mathcal N(\mu,I_d),\qquad u_\star=\mu/\|\mu\|,\qquad \mu\ne0 .
\]
We measure \emph{source alignment} by $c=u^\top u_\star$, the cosine of the angle between the source and the target. In the ratings example, this equals the model's correlation with the population means. The panel's \emph{reliability} is the fraction of its expected squared variation due to differences in those means. The \emph{signal strength} $\kappa=\|\mu\|^2$ and the reliability $\rho_{\mathrm{panel}}=\kappa/(\kappa+d)$ determine each other.
\end{samepage}

Our benchmark is an \emph{informed learner} who knows both the angle and the strength. These fix the projection $\tau$ of $\mu$ onto $u$ and the length $\ell$ of the perpendicular component, or \emph{residual}. The learner must still estimate the residual direction from $X$. Let $V$ be the best expected cosine this learner can guarantee over all residual directions. For a unit estimate $\widehat u$, define \emph{regret} by
\[
 \reg_{\widehat u}(\mu)=V-\E_\mu[\widehat u^\top u_\star].
\]
For a given set of targets, \emph{minimax regret} is the smallest worst-case regret over all rules with the available information.

\paragraph{Why the worst case moves.}
Consider $\sqrt d\ll\kappa\ll d$, where $a\ll b$ means $a/b\to0$. The panel can estimate its own reliability accurately even though it estimates direction poorly. In Figure~\ref{fig:peaks}a, $y=(d-1+\kappa)c^2/\kappa$ is approximately the model's squared correlation divided by the panel's reliability. With neither number known, regret peaks at A.
Why does knowing the strength halve regret there yet reduce worst-case regret by only $8.1\%$?

At A, projection and residual length errors contribute equally. The mean is nearly perpendicular to the source, so $|\tau|\ll\ell$. With strength fixed, a small change in $\tau$ barely affects $\ell=\sqrt{\kappa-\tau^2}$. Knowing the strength thus removes the second contribution to leading order. The peak shifts to B, where the model's correlation is zero. With zero projection, changing the residual length cannot turn the informed direction. Projection error alone costs almost as much at B as both errors at A.

Figure~\ref{fig:peaks}b shows uncertainty in the projection and squared residual length. Along each axis, one radius represents one standard deviation of the estimation error. In the limit, motion along a ray from $O$ leaves the informed direction unchanged to first order. At a given target, a narrower wedge therefore means less regret. At B, knowing the strength leaves the projection free along the horizontal segment. Knowing the angle fixes it at zero, leaving the orange segment on a single ray.

\subsection{Main results}

How general is the contrast in Figure~\ref{fig:peaks}? We summarize Theorems~\ref{thm:global}, \ref{thm:local} and~\ref{cor:const} informally.
\begin{list}{\labelenumi}{%
  \usecounter{enumi}%
  \settowidth{\labelwidth}{3.}%
  \setlength{\leftmargin}{\dimexpr\labelwidth+\labelsep\relax}%
}
\item \textbf{Adaptation without either number (Section~\ref{sec:global}).}
Our James--Stein rule $R$ shrinks only the residual component of $X$ and normalizes the result. At every strength it matches the minimax regret rate for a learner who knows that strength.
This adaptation does not require learning the angle. Proposition~\ref{prop:test} compares an aligned mean with $\kappa\asymp\sqrt d$ to a $45^\circ$ alternative with the same projection onto the source and twice the strength. With strength and residual direction unknown, no test reliably distinguishes the two. Yet $R$ incurs $O(d^{-1/2})$ regret under both hypotheses, well below the worst-case rate $d^{-1/4}$.
\item \textbf{Comparing at the same target (Section~\ref{sec:local}).}
We compare three learners on the same neighborhood of means. One knows neither number, one knows the strength, and one knows the angle. Let $r_\kappa$ and $r_c$ be the fractions of the first learner's leading minimax regret that remain when the strength or the angle is known, respectively. If $X$ and $u$ alone suffice to estimate the squared residual length with vanishing relative error, then
\[
 r_c\ \le\ \frac{r_\kappa(1-r_\kappa)}{1+3r_\kappa}\ \le\ \frac19 .
\]
Since the middle expression never exceeds $r_\kappa$, knowing the angle is at least as valuable locally as knowing the strength. The bound on $r_c$ is sharp for every $r_\kappa$.
\item \textbf{Comparing the worst cases (Section~\ref{sec:worst}).}
Over all directions and strengths of at least $\kappa$, with $\sqrt d\ll\kappa\ll d$, knowing the strength reduces leading minimax regret by \textbf{8.1\%}, while knowing the angle reduces it by \textbf{89.1\%}.
\end{list}

\subsection{Two signal regimes}\label{sec:why}

At $\kappa\asymp\sqrt d$, noise hides most of the residual in Proposition~\ref{prop:test}. For the same observation, a $45^\circ$ change in the target then barely turns the informed direction.

For the stronger signals in Figure~\ref{fig:peaks}, $\|X\|^2-d$ estimates $\kappa$ with standard deviation $\sqrt{2d+4\kappa}$, small relative to $\kappa$. Yet eliminating this error halves leading regret at A. What matters is how far the error turns the informed direction.

\subsection{Proof techniques}

To measure this turn, we express the errors in the projection and the squared residual length in units of their standard deviations. A single linear combination of these errors determines the turn to first order. Knowing one number restricts the parameters to a curve. The squared cosine between the coefficient vector and the curve's tangent gives the fraction of regret left (Section~\ref{sec:hint}).

When the squared length of a Gaussian mean is proportional to dimension, \citet[Theorem~3.2]{beran1992stein} gives the sharp local cost of estimating it. Our upper bound requires the derivative of the informed direction with respect to the squared residual length at a fixed observation. Substituting a typical observation first changes the leading constant (Section~\ref{sec:matching}). For the lower bound, we vary the mean along a path where the disclosed number stays constant so it cannot identify the target. An observation-dependent weight in the van Trees argument \citep{gill_levit_1995,gassiat_stoltz_2024} recovers the same derivative even as the hardest angles approach $90^\circ$.

\subsection{Relation to prior work}

We measure source quality by an angle, as \citet{Gu_2025} do for regression coefficients. \citet{pmlr-v167-cutkosky22a} study an initial hint in stochastic linear bandits. Our learner observes the full vector $X$ before choosing one direction.

\paragraph{What the oracle knows.}
For one source in parametric estimation, \citet{chakraborty2026statistical} bound the ratio of adaptive to oracle risk by a polylogarithmic factor. \citet{Armstrong_2025} minimize the worst-case ratio for scalar estimation when the oracle knows a bias bound. In empirical Bayes the oracle knows the prior \citep{polyanskiywu2021}. Our benchmark knows two features of a fixed mean. Additive regret separates their values on the same targets even when rates agree.

\paragraph{Known length and shrinkage.}
\citet[Theorem~2.1]{beran1992stein} gives the optimal estimator of a Gaussian mean of known length. \citet[Theorem~3.1]{Marchand_1993} bounds the excess squared error of the best linear estimator as restated by \citet[Lemma~B.3]{Dicker_2016}. These results give the residual part of our benchmark and help bound its value. The worst cases in Section~\ref{sec:worst} require sharp regret bounds even for squared residual lengths far below the dimension.

Under squared error, shrinking toward a point or subspace \citep{stein1956inadmissibility,james1961estimation,lindley1962discussion} can dominate preliminary testing \citep{sclove1972nonoptimality}. \citet{hansen_2016} studies local minimax risk near a restricted model. We shrink toward the line spanned by the source and normalize the result. \citet{Goldberg_2023} use both operations in eigenvector estimation.
Our lower bound uses a tangent projection as in constrained estimation \citep{gormanHero1990}. The informed direction we track depends on the data, as in prediction \citep{onzon2011}. The same data determine the cost of a rotation.

\section{What the informed learner can recover}\label{sec:setup}

Assume $d\ge4$ in the model of Section~\ref{sec:intro}. For $n$ independent $Y_i\sim\mathcal N(\theta,I_d)$, the sufficient statistic $X=\sqrt n\,\bar Y$ gives $\mu=\sqrt n\,\theta$ and $\kappa=n\|\theta\|^2$. Rules may use independent randomization (Appendix~\ref{app:global}). If $u$ is random, we condition throughout on its observed value and assume $X\mid u\sim\mathcal N(\mu,I_d)$. Training the model on the panel's own ratings can violate this assumption.

\begin{figure}[!t]
\centering
\includegraphics[width=\linewidth]{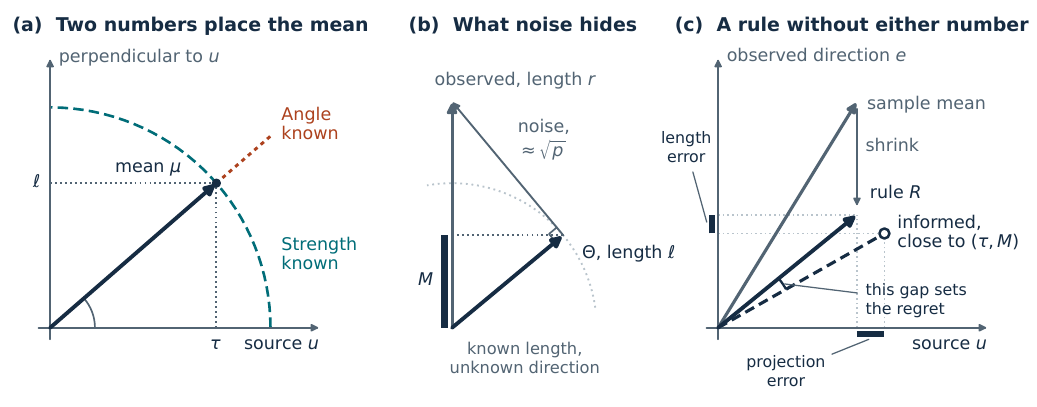}
\plotcaption[-16pt]{(a) Residual $\Theta$ of length $\ell$ in $p=d-1$ dimensions. (b) Typical projection $M$ from~\eqref{eq:size} onto the observed residual direction $e$. (c) Vectors before normalization for $R$ (solid) and the informed learner (dashed).}\label{fig:setup}
\end{figure}

To see what the angle and strength determine, decompose the mean and the observation along the source line and perpendicular to it (Figure~\ref{fig:setup}a),
\[
 \mu=\tau u+\Theta,\qquad X=Tu+X_\perp,\qquad
 \tau=\sqrt\kappa\,c,\qquad T=u^\top X .
\]
Let $p=d-1$ be the dimension of $u^\perp$. Write $\Theta=\ell\xi$ with $\ell\ge0$ and $\xi$ a unit vector in $u^\perp$, arbitrary when $\ell=0$. The squared residual length is $\eta=\ell^2=\kappa(1-c^2)$. Write $r=\|X_\perp\|$ and $e=X_\perp/r$, choosing directions arbitrarily on null events where normalization fails.
The pair $(\tau,\eta)$ carries the same information as $(\kappa,c)$. We observe independent statistics for its two coordinates,
\begin{equation}\label{eq:noise}
 T\sim\mathcal N(\tau,1),\qquad
 U=r^2\sim\chi^2_p(\eta),\qquad
 \E U=p+\eta,\qquad s^2=\Var U=2p+4\eta .
\end{equation}

The informed learner knows $(\tau,\eta)$, leaving only $\xi$ unknown. Its best guaranteed expected cosine over all residual directions is
\[
 V(\tau,\eta)=\sup_{\widehat u\ \mathrm{given}\ (\tau,\eta)}
 \inf_\xi \E_\mu[\widehat u^\top u_\star].
\]
A rule favoring one $\xi$ can have negative regret there. We find a rule that maximizes the average cosine over a uniform $\xi$ and performs equally well at every $\xi$.

\begin{proposition}[Informed direction]\label{prop:oracle}
For $d\ge4$, put $A_p(x)=I_{p/2}(x)/I_{p/2-1}(x)$, a ratio of modified Bessel functions, with $A_p(0)=0$. Let
\[
 m=m(\eta,r)=\ell A_p(\ell r),\qquad \beta=(\tau,m),\qquad N=\|\beta\| .
\]
In the basis $(u,e)$ the informed direction is $q=\beta/N$, and $V=\E[N]/\sqrt\kappa$.
\end{proposition}
\begin{proof}
With $\xi$ uniform, its posterior density is proportional to $\exp(\ell r\,\xi^\top e)$, with mean $A_p(\ell r)e$ \citep{mardia1999directional}. Thus the posterior mean of $\Theta$ is $me$ \citep[eqs.~(2.7)--(2.10)]{beran1992stein}, and that of $\mu$ has coordinates $\beta$. Its direction maximizes the conditional expected cosine. Rotations fixing $u$ give the same score at every $\xi$, so the rule attains this average in the worst case.
\end{proof}

\paragraph{How much does a rotation cost?}
With $\xi$ uniform, let $w$ be the coordinates of the decision projected onto $(u,e)$, averaging out any randomization. The posterior mean of $u_\star$ has length $Q=N/\sqrt\kappa$. Since $\|w\|\le1$,
\begin{equation}\label{eq:reduction}
 \sup_\xi\reg_{\widehat u}(\mu)
 \ \ge\ \E[Q(1-w^\top q)]
 \ \ge\ \tfrac12\E[Q\|w-q\|^2] .
\end{equation}
The middle expression is the regret averaged over $\xi$. Equivariance under rotations fixing $u$ gives equality on the left. A deterministic unit decision in the plane spanned by $u$ and $e$ has $\|w\|=1$, giving equality on the right. The weight $Q$ measures how much a given rotation costs on this particular sample.

\paragraph{How much of the residual survives?}
The informed learner knows the length $\ell$ but can use only $m$ along the observed direction $e$ (Figure~\ref{fig:setup}b). To approximate $m$ and the total length $N$, put
\begin{equation}\label{eq:size}
 b=\sqrt{p+\eta},\qquad M=\eta/b,\qquad D=\sqrt{\tau^2+M^2},\qquad
 \bar V=D/\sqrt\kappa .
\end{equation}
Here $b$ is the root mean square of $r$, $M$ approximates $m$ and $D$ approximates $N$. Using the risk comparison of \citet{Marchand_1993}, Appendix~\ref{app:moments} shows $\E(m-M)^2\le2$ and $|V-\bar V|\le1/(\kappa\bar V)$. At $\eta=\sqrt p$ the residual has length $p^{1/4}$, yet $M<1$.

\paragraph{Classification with synthetic data.}
Let $x_i\mid y_i\sim\mathcal N(y_i\theta,I_d)$ with $y_i=\pm1$. The $n$ real examples give $Y_i=y_i x_i$ and $\kappa=n\|\theta\|^2$. Let $u$ point from the negative to the positive class mean in an independent synthetic sample. Even unlimited generation can leave $u$ misaligned with $\theta$. On a fresh example $(x,y)$, a unit linear classifier through the origin has mean signed margin $\E[y\widehat u^\top x\mid\widehat u]=\widehat u^\top\theta$. Dividing by the maximum $\|\theta\|$ gives our cosine $\widehat u^\top u_\star$.

\section{Knowing the strength leaves the worst-case rate unchanged}\label{sec:global}

Without either number, we estimate $\tau$ by $T$ and $m\approx\eta/b$ by $(U-p)/r$. Adding the James--Stein correction of two to the numerator and taking its positive part gives
\begin{equation}\label{eq:rule}
 j=\frac{(U-p+2)_+}{r},\qquad
 R=\frac{Tu+j e}{\|Tu+j e\|},\qquad x_+=\max\{x,0\}.
\end{equation}
Thus $R$ shrinks only the residual (Figure~\ref{fig:setup}c) and is unchanged almost surely if we reverse $u$.

\begin{theorem}[Global regret]\label{thm:global}
For $d\ge4$ and $\kappa>0$, let
\[
 \mathcal L_\kappa=\min\left\{1,\ \kappa^{-1/2},\
                    \frac{\sqrt{\kappa+d}}{\kappa^{3/2}}\right\}.
\]
For absolute constants $C_1,C_2>0$,
\[
 C_1\mathcal L_\kappa
 \le\inf_{\widehat u\ \mathrm{given}\ \kappa}
       \sup_{\|\mu\|^2=\kappa}\reg_{\widehat u}(\mu)
 \le\sup_{\|\mu\|^2=\kappa}\reg_R(\mu)
 \le C_2\mathcal L_\kappa .
\]
\end{theorem}
The same rule $R$ works at every strength. Its rate depends on the signal length $\sqrt\kappa$ and the usable residual at orthogonality $M_\kappa=\kappa/\sqrt{p+\kappa}$. Up to constants, each length contributes a factor to the denominator of $\mathcal L_\kappa$ once it exceeds one noise unit (Figure~\ref{fig:map}). Both factors arise when we convert a uniform error bound into a regret bound. Before normalization, $T$ estimates $\tau$ with mean squared error one and $j$ estimates $m$ with mean squared error at most two (Lemma~\ref{lem:stein}), so
\begin{equation}\label{eq:error}
 E_R^2=(T-\tau)^2+(j-m)^2,\qquad \E E_R^2\le3 .
\end{equation}
The larger $N$ is, the less a given error can turn the informed direction. For the coordinates $\widehat q$ of $R$, the triangle inequality gives $N\|q-\widehat q\|\le2E_R$. Both inequalities in~\eqref{eq:reduction} are equalities for $R$. Controlling $N$ around $D$ therefore yields an upper bound of order $1/(\sqrt\kappa D)$. Since $D\ge M_\kappa$, this gives the last term in $\mathcal L_\kappa$ (Appendix~\ref{app:norm}).

\paragraph{The cost of an unknown sign.}
A learner given $\kappa$ and $|c|$ lacks only the sign of the projection $\tau$ to match the benchmark. Yet the lower bound in Theorem~\ref{thm:global} still applies.
For $\kappa\ge1$ take $\tau=\pm1$ with equal probabilities and $\xi$ uniform. Only $T$ distinguishes the signs. The posterior mean of $\tau$ is $\tanh T$, so uncertainty about the sign shortens the posterior mean of $\mu$. This loss of length gives the bound (Figure~\ref{fig:sign}). For $\kappa<1$ the means $\pm\sqrt\kappa\,u$ suffice (Appendix~\ref{app:signmix}).

If we know the sign instead of $|c|$, we can orient $u$ so that $c\ge0$. For weak signals we can then follow $u$, but for strong signals we must still decide how far to turn away from it.

\begin{corollary}[Known sign]\phantomsection\label{cor:sign}
For $d\ge100$ and a learner given $\kappa$, the minimax regret over $c\ge0$ has order $\mathcal L^+_\kappa=\min\{\sqrt{\kappa/(\kappa+d)},\sqrt{\kappa+d}/\kappa^{3/2}\}$ with absolute constants.
\end{corollary}
Returning $u$ for $\kappa\le\sqrt d$ and using $R$ above this threshold attains the rate. Thus knowing the sign improves the rate only for $\kappa\ll\sqrt d$. Without the strength no single rule attains $\mathcal L^+_\kappa$ at every $\kappa$ (Appendix~\ref{app:sign}).

\paragraph{An angle can be hard to learn and cost little to ignore.}
At $\kappa\asymp\sqrt d$ the worst-case rate is $d^{-1/4}$. For angles bounded away from $90^\circ$,~\eqref{eq:point} in Appendix~\ref{app:global} gives $R$ the faster rate $O(d^{-1/2})$. Even then the data need not distinguish the angles when the strength is unknown.

\begin{proposition}[Equal projections]\label{prop:test}
Let $d\ge4$, $a=p^{1/4}$, and $\xi$ be uniform on the unit sphere of $u^\perp$. For
\[
 H_0:\ \mu=a u,\qquad H_1:\ \mu=a u+a\xi ,
\]
every test has type I error or mixture type II error at least $0.29$. At every target in these hypotheses, $\reg_R(\mu)\le6/\sqrt p$.
\end{proposition}
Both hypotheses give the same distribution for $T$. Under $H_1$ the target turns by $45^\circ$. Since $M<1$ and $\tau=p^{1/4}$, the typical turn of the informed direction is of order $p^{-1/4}$ (Figure~\ref{fig:worlds}, Appendix~\ref{app:testing}).

\section{What each number tells us about the turn}\label{sec:local}

What does each number save when $M=\eta/\sqrt{p+\eta}\to\infty$, or equivalently when the noise level $s$ of $U-p$ becomes negligible relative to $\eta$? To go beyond the rate in Theorem~\ref{thm:global}, we need to isolate the part of the error in~\eqref{eq:error} that turns the estimate.
The source $u$ and the observed residual direction $e$ span the decision plane. In this basis the informed estimate $(\tau,m)$ is typically close to $(\tau,M)$, at distance $D$ from the origin. Only the component of the error along the unit tangent $t=(-M,\tau)/D$ changes this direction to first order (Figure~\ref{fig:rotation}a).

\paragraph{How the two errors combine.}
Let $H=(U-b^2)/s$ be the standardized error in $U-p$. By~\eqref{eq:noise}, the error vector $Z_*=(T-\tau,H)$ has mean zero and identity covariance. In the residual coordinate, $j-m$ is close to $\sigma H$ with $\sigma=2b/s$. The root mean square error of this approximation is $O(1/M)$ (Section~\ref{sec:matching}). Projecting the two coordinate errors onto $t$ gives
\[
 t^\top(T-\tau,j-m)=v^\top Z_*+O_{L^2}(1/M),\qquad
 v=\frac{(-M,\sigma\tau)}{D}.
\]
Thus $t$ describes a rotation in the decision plane, while the sensitivity $v$ tells us which combination of the two measurement errors produces it. Normalization divides the tangential error by $D$ to first order. The cosine loss in~\eqref{eq:reduction} weights the squared rotation by approximately $D/(2\sqrt\kappa)$. We call the resulting leading regret the local price
\begin{equation}\label{eq:price}
 P=\frac{\E[(v^\top Z_*)^2]}{2\sqrt\kappa D}
  =\frac{\|v\|^2}{2\sqrt\kappa D}
  =\frac{M^2+\sigma^2\tau^2}{2\sqrt\kappa D^3}.
\end{equation}
The numerator adds the costs of projection and residual length errors. At $\tau=0$ only projection error matters. For every $\eta>0$, Appendix~\ref{app:gain} gives $|\reg_R/P-1|\le C/(1+M)$ with an absolute constant $C$.
How much of this regret is unavoidable?

\subsection{One local comparison for three learners}\label{sec:hint}

Measure parameter changes in noise units $(d\tau,d\eta/s)$. Without extra information both coordinates can vary freely. Fixing the strength or the angle confines $(\tau,\eta)$ to a curve. At fixed strength, $\tau^2+\eta=\kappa$, so $d\eta=-2\tau\,d\tau$. At fixed angle, rescaling the mean by $\lambda>0$ gives $(\lambda\tau,\lambda^2\eta)$. Differentiating at $\lambda=1$ gives the direction $(\tau,2\eta/s)=(\tau,\sigma M)$ in noise units. The two unit tangents are therefore
\[
 a_\kappa=\frac{(s,-2\tau)}{\sqrt{s^2+4\tau^2}},\qquad
 a_c=\frac{(\tau,\sigma M)}{\sqrt{\tau^2+\sigma^2M^2}} .
\]
At A in Figure~\ref{fig:peaks}, the tangent at fixed strength becomes horizontal as $-2\tau/s\to0$. Both formulas hold at $\tau=0$ for $\eta>0$, where $v=(-1,0)$. Knowing the strength leaves the projection free to vary to first order, while knowing the angle fixes it at zero.

\begin{figure}[!t]
\centering
\includegraphics[width=\linewidth]{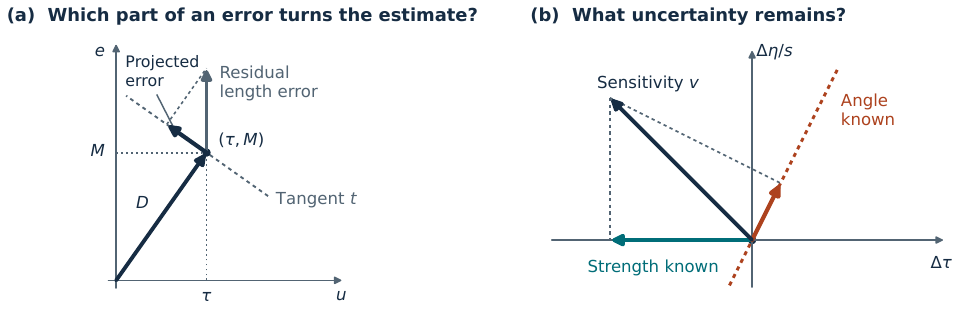}
\plotcaption[-15pt]{Limiting geometry at A in Figure~\ref{fig:peaks}. (a) Only error along $t$ turns the estimate to first order. (b) Project $v$ onto each tangent to find how much of that error remains.}\label{fig:rotation}
\end{figure}

Let $I\in\{\emptyset,\kappa,c\}$ indicate which number the learner receives, with $\emptyset$ denoting neither. The spaces of allowed changes are $\mathcal T_\emptyset=\R^2$, $\mathcal T_\kappa=\operatorname{span}(a_\kappa)$ and $\mathcal T_c=\operatorname{span}(a_c)$. Only the orthogonal projection $\Pi_{\mathcal T_I}v$ affects the turn along these changes. This predicts a remaining fraction $r_I$ and price $P_I$ (Figure~\ref{fig:rotation}b),
\begin{equation}\label{eq:hintprice}
 r_I=\frac{\|\Pi_{\mathcal T_I}v\|^2}{\|v\|^2},\qquad
 P_I=P r_I,\qquad
 (r_\emptyset,r_\kappa,r_c)=(1,\cos^2\angle(v,a_\kappa),\cos^2\angle(v,a_c)).
\end{equation}

\paragraph{What each learner observes.}
We compare all three learners on the same square in noise units (Figure~\ref{fig:square} in Appendix~\ref{app:common}). Fix a center $(\tau_0,\eta_0)$ with $\eta_0>0$. A subscript zero denotes evaluation at the center, where $T$ and $U$ have standard deviations $1$ and $s_0$. For a half-width $W>0$, the set $\mathcal U_W$ consists of all means with arbitrary residual direction and
\[
 |\tau-\tau_0|\le W,\qquad |\eta-\eta_0|\le Ws_0 .
\]
At each target the learner observes $X,u$ and $I(\mu)$, which returns a constant, $\|\mu\|^2$ or $c$. For example, the learner given the strength sees the actual value $\tau^2+\eta$, which varies across the square. On a set $\mathcal A$ write
\[
 \mathfrak R_I(\mathcal A)=\inf_{\widehat u}\sup_{\mu\in\mathcal A}
       \reg_{\widehat u(\,\cdot\,,u,I(\mu))}(\mu),
\]
where the infimum is over measurable rules. On $\mathcal U_W$, knowing both numbers gives zero minimax regret because all residual directions are possible.

\paragraph{How to use one number.}
Knowing the strength gives the mean $d+\kappa$ of $\|X\|^2$. The rule $R_\kappa$ uses the excess $\|X\|^2-d-\kappa$ to correct both $T$ and $U$. With $0<|c|<1$ known, put $\zeta=(1-c^2)/c^2$, so $\eta=\zeta\tau^2$. The residual now gives a second estimate of $\tau$, namely $\widetilde\tau=\operatorname{sign}(c)\sqrt{(U-p)_+/\zeta}$. The rule $R_c$ combines $T$ and $\widetilde\tau$ in proportion to their estimated precisions. It returns $e$ at $c=0$ and $cu$ at $|c|=1$, exactly matching the informed direction. Equations~\eqref{eq:rulek} and~\eqref{eq:rulec} give the full rules. Write $R_\emptyset=R$.

\begin{theorem}[Local value of information]\label{thm:local}
For $d\ge4$, $W\ge1$ and $M_0\ge C_*(1+W)$, each of the three learners satisfies
\begin{equation}\label{eq:local}
 \frac{\mathfrak R_I(\mathcal U_W)}{P_0}
 =r_{I,0}+O\left(\frac{1+W}{M_0}+\frac1{W^2}\right).
\end{equation}
The same expansion holds for $\sup_{\mu\in\mathcal U_W}\reg_{R_I}(\mu)/P_0$. The rules use neither the center nor $W$. All constants are absolute.
\end{theorem}
For $1\ll W\ll M_0$, projection gives the leading minimax regret on the scale $P_0$ for all three learners, even across $\tau=0$. How much can the two fractions differ?

\subsection{How the two fractions constrain each other}\label{sec:fractions}

If knowing the strength halves the local price, knowing the angle leaves at most one tenth of the original price. More generally, for every $\eta>0$ the geometric fractions in~\eqref{eq:hintprice} satisfy
\begin{equation}\label{eq:frontier}
 \boxed{\displaystyle r_c\le \mathcal F(r_\kappa),\qquad
 \mathcal F(\rho)=\frac{\rho(1-\rho)}{1+3\rho}\quad (0\le\rho\le1).}
\end{equation}
Point A in Figure~\ref{fig:peaks}b attains this bound in the limit at $r_\kappa=1/2$. For any $\rho\in[0,1]$,
\[
 \frac19-\mathcal F(\rho)=\frac{(1-3\rho)^2}{9(1+3\rho)} .
\]
Thus the bound peaks at $1/9$ for $r_\kappa=1/3$. The profiles in Section~\ref{sec:worst} trace the full boundary in the limit (Figure~\ref{fig:prices}c).

Why does knowing the angle leave so little regret? With the angle fixed, the pair $(\tau,\ell)$ can only be rescaled. If $m$ grew in proportion to $\ell$, rescaling would leave the informed direction unchanged. Shrinkage accounts for the remaining sensitivity, as $v^\top a_c$ is proportional to $\sigma^2-1=p/(p+2\eta)$.

To derive~\eqref{eq:frontier}, compare the two terms in the numerator of~\eqref{eq:price}. The residual length error contributes $x=\sigma^2\tau^2/M^2$ times as much as the projection error. For $\tau\ne0$, substituting the two tangents into~\eqref{eq:hintprice} gives
\[
 \frac1{r_c}-\frac4{1-r_\kappa}
   =\left(1+\frac{4\eta}p\right)(1+x)
   \ge \frac1{r_\kappa},
\]
where the last step uses $(1+x)r_\kappa\ge1$ (Appendix~\ref{app:geo}). Rearranging gives~\eqref{eq:frontier}. At $\tau=0$ the pair is $(1,0)$. By Theorem~\ref{thm:local}, the bound holds up to $o(1)$ for the ratios of minimax regrets to $\mathfrak R_\emptyset$ on the same square as $W\to\infty$ and $W/M_0\to0$.

\subsection{Proof sketch for the matching upper and lower bounds}\label{sec:matching}

Fluctuations in $U$ govern both the error of $R$ and the information about $\eta$. For $\eta=ap$ with fixed $a>0$, $s^2=p(2+4a)$ sets the scale in Beran's local bound. Let $f_{p,\eta}$ be the density of $U$ and $S=\partial_\eta\log f_{p,\eta}(U)$ its score. For any $\eta>0$, conditional Gaussian moments give (Appendix~\ref{app:score})
\begin{equation}\label{eq:score}
 rm=\eta+2\eta S,\qquad U-b^2=s^2S+\Delta_U,\qquad
 \E[(U-b^2)\Delta_U]=0,\qquad \E \Delta_U^2\le2+1/\eta .
\end{equation}
The remainder $\Delta_U$ controls both bounds. The Fisher information in noise units is $s^2\E S^2=1+\E \Delta_U^2/s^2$. For $M\ge1$, the same identities give $\|j-m-\sigma H\|_{L^2}\le C/M$ even for $\eta/p\to0$ or $\eta/p\to\infty$ (Appendix~\ref{app:local}).
The correction in $R_\kappa$ and the precision weights in $R_c$ retain only the noise along the corresponding tangent $a_I$ to first order (Appendices~\ref{app:strength} and~\ref{app:angle}). The resulting tangential error $(v^\top a_I)(a_I^\top Z_*)$ has variance $(v^\top a_I)^2$, the numerator in~\eqref{eq:hintprice}.

\paragraph{Why the observation stays fixed.}
Differentiating $m(\eta,r)$ at fixed $r$ recovers the coefficient $\sigma$ in the error of $R$. For $M\ge1$, Appendix~\ref{app:derivative} gives $(s/b)\E[r\,\partial_\eta m]=\sigma+O(b^{-2})$. At $\eta=p$, $\sigma^2=4/3$, whereas differentiating the typical value $M$ gives $(s\,dM/d\eta)^2=27/16$ (Figure~\ref{fig:fixedobs}).

\paragraph{One path for each learner.}
For a lower bound we can restrict the square to a path through its center. With neither number given, we move along $v_0$, the direction of greatest first-order sensitivity in noise units.
When the learner knows one number, we want that number to reveal nothing about position along the path. Consider the tangent line to $\tau^2+\eta=\kappa_0$ at the center. A step $(\Delta\tau,\Delta\eta)=(\delta,-2\tau_0\delta)$ along this line raises the strength to $\kappa_0+\delta^2$. A learner who knows the center and the exact strength could recover $|\delta|$ without observing $X$. We therefore keep the disclosed number constant by following its level curve, initially along $a_{\kappa,0}$ or $a_{c,0}$ (Figure~\ref{fig:square}).

Measure position $h$ along the path in noise units. Take $\xi$ uniform and a smooth prior on $h$ vanishing at both ends. Let $f$ be the joint density of $h$ and the data. To isolate the turn, use the rotation $J(x,y)=(-y,x)$ and set
\[
 G=\frac{rN}{b_0D_0^2}J\beta,\qquad F=\frac{\partial_h(fG)}{f}.
\]
At fixed data, the learner's decision $w$ stays constant along this path while the informed direction $q$ can turn. Integration by parts therefore gives $\E[w^\top F]=0$ and hence $\E[(w-q)^\top F]=\E[G^\top\partial_h q]$. The factor $N$ cancels the denominator from differentiating $q$, and $r$ lets us use the mean of $r\,\partial_\eta m$ above. Weighted Cauchy--Schwarz in~\eqref{eq:reduction} yields the same squared projection that controls the error of each rule on the full square (Lemma~\ref{lem:path}, Appendix~\ref{app:common}).

\section{Why the hardest angle changes}\label{sec:worst}

Equation~\eqref{eq:frontier} compares learners near the same target. Where does each learner lose the most? We answer this for $\sqrt p\ll\kappa\ll p$.

\paragraph{Near a fixed angle, either number helps.}
Consider a center with fixed $0<|c_0|<1$. We can estimate $\eta$ from $T^2$ using either $\kappa-(T^2-1)$ or $\zeta(T^2-1)$, depending on which number we know. Both fluctuate on the scale $\sqrt\kappa$, much less than the $\sqrt p$ scale of $U-p$.
On the common square with $1\ll W\ll M_0$, either number reduces local minimax regret from order $1/\kappa$ to order $1/p$. At $45^\circ$ (Figure~\ref{fig:prices}a), knowing the strength leaves asymptotically nine times as much regret as knowing the angle. Since $r_{\kappa,0},r_{c,0}\to0$, we use the relative bounds in Appendix~\ref{app:fixed}. The fixed-angle approximations cease to be uniform when $c^2$ is of order $\kappa/p$.

\subsection{Near orthogonality the measurements exchange roles}\label{sec:near}

\begin{figure}[!t]
\centering
\includegraphics[width=\linewidth]{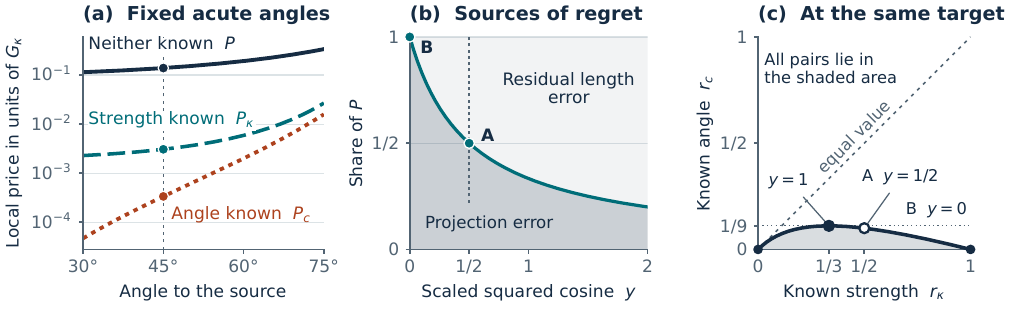}
\plotcaption{(a) Log scale, $p=10^8$, $\kappa=10^6$, $G_\kappa$ from Section~\ref{sec:near}. (b) Limiting shares of the errors in~\eqref{eq:price}. (c) As $y$ increases, $(r_\kappa,r_c)$ traces the boundary from right to left.}\label{fig:prices}
\end{figure}

As $|c|$ approaches zero, $\zeta(T^2-1)$ becomes noisy. With the angle known, the residual now helps estimate $\tau$. The estimates $T$ and $\widetilde\tau$ have comparable precision when $\tau^2$ is of order $M^2$. Since $M\sim M_\kappa$ here, we use the scales
\[
 y=\frac{\tau^2}{M_\kappa^2}=\frac{p+\kappa}{\kappa}c^2,\qquad
 G_\kappa=\frac{1}{\sqrt\kappa M_\kappa}=\frac{\sqrt{p+\kappa}}{\kappa^{3/2}} .
\]
For fixed $y$, substituting $M/M_\kappa\to1$, $\sigma\to\sqrt2$ and $\tau/s\to0$ in~\eqref{eq:price} and~\eqref{eq:hintprice} gives
\begin{equation}\label{eq:profiles}
 \frac{(P,P_\kappa,P_c)}{G_\kappa}\ \longrightarrow\
 \frac{1}{2(1+y)^{3/2}}\left(1+2y,\quad 1,\quad \frac{y}{y+2}\right).
\end{equation}
In the first profile, projection and residual length errors contribute in the ratio $1:2y$ (Figure~\ref{fig:prices}b). Knowing the strength removes the second term.

\noindent Dividing the last two profiles by the first at the same $y$ gives
\[
 r_\kappa\longrightarrow \frac{1}{1+2y},\qquad
 r_c\longrightarrow \frac{y}{(1+2y)(y+2)}
 =\mathcal F\left(\frac{1}{1+2y}\right).
\]
This traces the upper boundary of~\eqref{eq:frontier} (Figure~\ref{fig:prices}c), reaching $(0,0)$ as $y\to\infty$.

Figure~\ref{fig:peaks}b shows these fractions at A and B. The ray from $O$ through $(\tau,\eta/s)$ becomes perpendicular to $v$ since $\eta/s=\sigma M/2$ and $\sigma\to\sqrt2$. By~\eqref{eq:hintprice}, the fraction left is the squared sine of the angle between the ray and the constraint tangent. At A the ray has slope one, so the horizontal tangent leaves $1/2$. The tangent to the parabola has slope two and leaves $1/10$.

In the ratings example, $p=d-1$ gives $c^2/\rho_{\mathrm{panel}}=y(1+1/(p+\kappa))$. The panel's expected correlation is asymptotic to $\sqrt{\rho_{\mathrm{panel}}}$ (Appendix~\ref{app:profiles}). At $y=1$ the magnitude $|c|$ therefore matches the panel's expected correlation to first order. The limiting fraction $r_c$ peaks here at $1/9$, while the limiting profile of the price $P_c=P r_c$ peaks at a smaller $y$.

\subsection{Worst-case regret above a minimum strength}

On a sphere of known radius, a learner given the angle knows both numbers. We therefore compare learners on $\mathcal A_{\ge\kappa}=\{\mu:\kappa'=\|\mu\|^2\ge\kappa\}$. All know the minimum $\kappa$. We evaluate $y$ at $\kappa'$ and $G_\kappa$ at the minimum. Appendices~\ref{app:band} and~\ref{app:narrow} quantify how much the strength must vary.

\begin{theorem}[Worst-case regret]\phantomsection\label{cor:const}
For $\sqrt p\ll\kappa\ll p$, $\mathfrak R_I(\mathcal A_{\ge\kappa})/G_\kappa\to A_I$. Each listed rule attains this limit. The last column locates asymptotically least favorable neighborhoods just above the minimum, with $y_*=(\sqrt{13}-1)/3$.
\[
\begin{array}{lccc}
 \text{Extra information }I & \text{Rule} & \text{Regret constant }A_I\ \downarrow & \text{Center }y\\
 \hline
 \text{Neither number} & R & 2\sqrt6/9\approx0.5443 & 1/2\\
 \text{Strength }\kappa' & R_{\kappa'} & 1/2=0.5000 & 0\\
 \text{Angle }c & R_c & \dfrac{y_*}{2(y_*+2)(1+y_*)^{3/2}}\approx0.0593 & y_*\approx0.8685
\end{array}
\]
\end{theorem}

\paragraph{Where the three profiles peak.}
To pass from the profiles at fixed $y$ in~\eqref{eq:profiles} to their peaks, Appendix~\ref{app:worst} controls regret uniformly over all angles and strengths above the minimum. Figure~\ref{fig:peaks}a measures each peak relative to the original maximum $2\sqrt6/9$. Knowing the strength moves the peak from A to B and lowers it by $8.1\%$. Knowing the angle moves it to $y_*\simeq0.869$, where the two estimates of the projection have comparable precision, and lowers it by $89.1\%$.

Both reductions persist if we know in advance that the source is positively correlated with the target (Appendix~\ref{app:signsharp}). This excludes B but leaves targets arbitrarily close to it. With the sign known, the full gain from the angle comes from learning the magnitude of the correlation.

\section{Discussion}

A source can help even when it is no better than the panel. Take $\sqrt p\ll\kappa\ll p$, $y=1$ and $c>0$, where the model's correlation with the population means matches the panel's expected correlation to first order. Combining their ratings with $R$ multiplies the panel's expected correlation by a factor tending to $\sqrt2$, a relative gain of about $41\%$ even as both correlations vanish (Appendix~\ref{app:profiles}). Without knowing either number, $R$ already achieves the informed learner's gain to first order. The two numbers differ in how much of the remaining gap they close. Near this target, knowing panel reliability leaves one third of the leading local minimax regret, while knowing the model's correlation leaves one ninth.

What if we have only a noisy estimate of one number? When people and a language model rate responses \citep{polo2025bridging}, the model's correlation with population means may vary across response sets. A second panel could report an estimate of this correlation for the responses at hand. As an idealization, suppose the report is independent of $X$ given $\mu$ and its known distribution depends on $\mu$ only through the number it estimates. A learner given that number can simulate the report. The gains in Theorem~\ref{cor:const} thus bound how much such reports can reduce leading worst-case regret. Appendix~\ref{app:reports} illustrates the role of precision in a local linear model. When the report and the sample estimate have equal error variance, the best linear unbiased correction recovers half the local gain from exact knowledge.

Why do the two numbers differ so much in value? At B in Figure~\ref{fig:peaks}, the model's correlation is zero, so any agreement with the panel comes from noise. Knowing the correlation tells us to discard the component of the ratings along $u$. Knowing panel reliability halves leading regret at A. At B it leaves the projection error untouched, and that error alone determines the leading regret. The value of information depends on which errors it removes and which targets remain hardest once it is available.

\clearpage
\section*{AI disclosure}
We used GPT-6.3 Astra and Claude Opus 5.5 for literature search,
preparation of figures, and writing support, under close author
supervision. We also used them to sketch initial proofs of the
corollaries, which the authors then checked, corrected, and
completed, and to double-check the theory. We prompted the models
with our own drafts, statements, and specifications. The authors
verified all AI-assisted content and take full responsibility for
the manuscript.

\bibliography{references}
\appendix
\section*{Guide to the proofs}
\addcontentsline{toc}{section}{Guide to the proofs}

Appendix~\ref{app:common} compares the three learners on the same neighborhood. Appendix~\ref{app:band} shows how the hardest neighborhood changes when the learner knows the strength or the angle.

\begingroup
\small
\newcommand{\proofat}[1]{\hyperref[#1]{\ref*{#1}~(\pageref*{#1})}}
\renewcommand{\arraystretch}{1.28}
\begin{center}
\begin{tabular*}{\linewidth}{@{\extracolsep{\fill}}lll@{}}
\hline\noalign{\vskip 2pt}
\textbf{Result} & \textbf{What the proof establishes} & \textbf{Appendix (page)}\\[2pt]
\hline\noalign{\vskip 2pt}
Theorem~\ref{thm:global} & The same rate for known and unknown strength & \proofat{app:moments}, \proofat{app:norm}, \proofat{app:signmix}\\
Corollary~\ref{cor:sign} & Value of the sign when the strength is known & \proofat{app:signproof}\\
Proposition~\ref{prop:test} & Why a $45^\circ$ change can be hard to detect & \proofat{app:testing}\\[2pt]
\hline\noalign{\vskip 2pt}
\textbf{Theorem~\ref{thm:local}} & Local minimax regret for all three learners & \proofat{app:common}\\
\quad Upper bounds & Pointwise bounds for $R$, $R_\kappa$ and $R_c$ & \proofat{app:gain}, \proofat{app:strength}, \proofat{app:angle}\\
\quad Lower bounds & One argument along three paths & \proofat{app:path}\\
Equation~\eqref{eq:frontier} & The sharp bound $r_c\le\mathcal F(r_\kappa)\le 1/9$ & \proofat{app:geo}\\
Fixed angles & Why $P_\kappa/P_c$ tends to nine at $45^\circ$ & \proofat{app:arc}, \proofat{app:ray}, \proofat{app:fixed}\\[2pt]
\hline\noalign{\vskip 2pt}
\textbf{Theorem~\ref{cor:const}} & Peak locations and worst-case constants & \proofat{app:profiles}, \proofat{app:band}\\
Positive correlations & Why all three constants stay the same & \proofat{app:signsharp}\\
Noisy reports & How exact knowledge bounds the gain & \proofat{app:reports}\\[2pt]
\hline
\end{tabular*}
\end{center}
\endgroup

\section{Global regret}\label{app:global}

We prove Theorem~\ref{thm:global} with $C_1=0.1$ and $C_2=6+2\sqrt6$. For $d\ge4$ we prove the pointwise bound
\begin{equation}\label{eq:point}
 \reg_R(\mu)\le\min\left\{2,\ \frac{2\sqrt3}{\sqrt\kappa},\
          \frac{6+2\sqrt6}{\sqrt\kappa D},\ \frac{6}{|c|\kappa}\right\},
\end{equation}
where we omit the last term when $c=0$.

\begin{figure}[t]
\centering
\includegraphics[width=\linewidth]{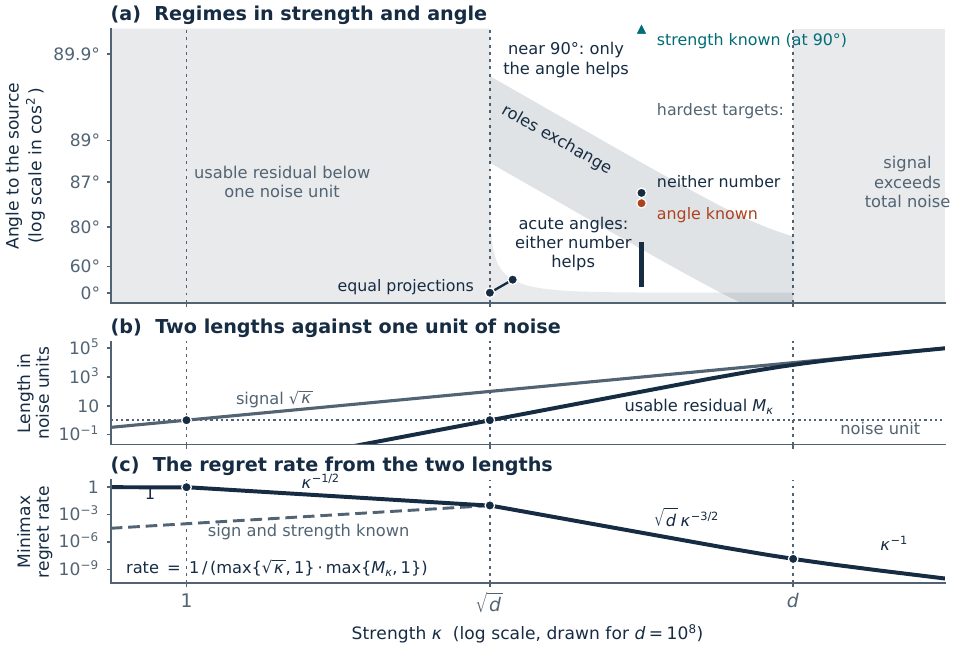}
\plotcaption[-11pt]{In (a), joined dots mark the pair in Proposition~\ref{prop:test}. The bar spans the angles in Figure~\ref{fig:prices}a and the band covers $0.1\le y\le10$. Peaks are shown for $\kappa=10^6$.}\label{fig:map}
\end{figure}

We first explain the reduction to $X$. Appendices~\ref{app:moments} and~\ref{app:norm} bound the informed length and the error in its residual coordinate, giving~\eqref{eq:point}. The last two subsections prove the minimax lower bound and analyze the test in Proposition~\ref{prop:test}.
Figure~\ref{fig:map}b shows the two lengths that set the rate $\mathcal L_\kappa$ in panel (c). The dashed curve gives $\mathcal L^+_\kappa$ when both sign and strength are known (Corollary~\ref{cor:sign}).

\suppressfloats[t]

The deviations $Y_i-\bar Y$ are independent of $X$ and their law is free of $\theta$. A randomized rule based on $X$ can therefore reproduce any rule based on the full sample.
For a known positive definite noise covariance $\Sigma$, replace $X$ and $\mu$ by $\Sigma^{-1/2}X$ and $\Sigma^{-1/2}\mu$ and use the unit source $\Sigma^{-1/2}u/\|\Sigma^{-1/2}u\|$. This gives the model of Section~\ref{sec:setup} with all lengths, angles and cosines in the original coordinates measured in the inner product $\langle x,z\rangle=x^\top\Sigma^{-1}z$.

\subsection{Two moments of the informed length}\label{app:moments}

Keep $(\tau,\eta)$ fixed. In the uniform mixture over $\xi$, $m e$ is the posterior mean of $\Theta$. Let $e_1,\ldots,e_p$ be the standard basis of $\R^p$. At a fixed $\Theta=\ell e_1$ in residual coordinates, write $X_\perp=\ell e_1+Z$ with $Z\sim\mathcal N(0,I_p)$. Given $r$, the density of $e$ is proportional to $\exp(\ell r e_1^\top e)$. Thus $\E[\Theta^\top e\mid r]=m$ also in the fixed model, and the law of $r$ is the same in both models. We use the fixed model for identities involving $Z$ and the mixture for bounds on arbitrary decisions.

Let $\lambda=\eta/b^2$. The best linear scalar multiple of $X_\perp$ for estimating $\Theta$ is $\lambda X_\perp$, with total squared risk $p\eta/b^2$. The spherical posterior mean has risk $\eta-\E m^2$. By orthogonality of conditional expectation, the difference in risks equals $\E(m-\lambda r)^2$. On the sphere of radius $\ell$ in dimension $p$ with unit noise variance, this difference is at most $1/p$ of the linear risk by \citet[Theorem~3.1]{Marchand_1993} as stated in \citet[Lemma~B.3]{Dicker_2016}. Thus
\begin{equation}\label{eq:marchand}
 0\le \E(m-\lambda r)^2=\E m^2-M^2\le\eta/b^2\le1 .
\end{equation}
For the first moment we claim
\begin{equation}\label{eq:first}
 \frac{\eta}{\sqrt{b^2+1}}\le\E m\le\frac{\eta}{\sqrt p}.
\end{equation}
For $\eta>0$, write $f_{p,\eta}$ for the density of $U$ and $S=\partial_\eta\log f_{p,\eta}(U)$. Differentiating the Gaussian density of $X_\perp$ at $\ell e_1$ yields $\E[Z_1\mid U]=2\ell S$. Indeed, integration against any bounded function of $U$ gives the same derivative for the marginal and full densities. Differentiation is justified locally in $\eta>0$ by a polynomial times an integrable Gaussian envelope. Since $r\Theta^\top e=\eta+\ell Z_1$,
\begin{equation}\label{eq:rm}
 rm=\eta+2\eta S .
\end{equation}
The Poisson mixture for $U$ gives $2\partial_\eta f_{p,\eta}=f_{p+2,\eta}-f_{p,\eta}$ by differentiating the Poisson weights. Thus $\E m=\eta\,\E_{p+2,\eta}U^{-1/2}$, where the subscript specifies degrees of freedom and noncentrality. Conditional on $K\sim\Pois(\eta/2)$, the latter radius has a central chi distribution with $k=p+2+2K$ degrees of freedom. For such a radius $C_k$, integration by parts gives $\E C_k=(k-1)\E C_k^{-1}$ and $\E C_k^{-2}=1/(k-2)$. Cauchy--Schwarz on each side gives
\[
 (k-1)^{-1/2}\le\E C_k^{-1}\le(k-2)^{-1/2}.
\]
Jensen's inequality on the left and $k-2\ge p$ on the right give~\eqref{eq:first}. For $\eta=0$ the claim is immediate.
Since~\eqref{eq:first} gives $M-\E m\le M/(2b^2)$ and $M^2/b^2=\lambda^2$, equation~\eqref{eq:marchand} yields
\[
 \E(m-M)^2\le\lambda+\lambda^2\le2\lambda,\qquad
 D^2-\lambda^2\le\tau^2+(\E m)^2\le(\E N)^2\le\E N^2\le D^2+\lambda .
\]
Dividing the difference of squares by $\sqrt\kappa(\E N+D)$ proves $|V-\bar V|\le\lambda/(\kappa\bar V)$. Since $\lambda<1$, these bounds imply the ones stated in Section~\ref{sec:setup}.

\subsection{Estimating the residual projection}\label{app:norm}

\begin{lemma}[Error before normalization]\label{lem:stein}
For $p\ge3$ and a threshold $h>0$, put $\gamma=\E r^{-2}$. Then
\[
 1+\E\big(r-h/r-\Theta^\top e\big)^2
 =2+(p-2)\gamma+(h-p+2)^2\gamma .
\]
The same upper bound holds for $1+\E\big[((U-h)_+/r-m)^2\big]$.
\end{lemma}
\begin{proof}
In the fixed model put $B_e=Z^\top e-(p-1)/r$. Applying the second-order Stein identity \citep[eq.~(2.7)]{Bellec_2021} to $e=X_\perp/r$, whose Jacobian is $(I-ee^\top)/r$, gives $\E B_e^2=1+(p-1)\gamma$. Ordinary Gaussian integration by parts applied to $X_\perp/r^2$ gives $\E(B_e/r)=-\gamma$. For both calculations one can regularize the denominators with $r^2+\delta^2$ in place of $r^2$ and let $\delta\downarrow0$. The first Jacobian has squared norm bounded by $C_p/r^2$, and the second has norm bounded by $C_p/r^2$. These are integrable since $\gamma=\E[1/(p-2+2K)]\le1/(p-2)$.

The residual error equals $B_e+(p-1-h)/r$. Expanding its square gives the identity. Conditioning on $r$ replaces $\Theta^\top e$ by $m$ at no greater risk. Since $m\ge0$, taking the positive part also reduces squared error.
\end{proof}

\noindent The one added on the left is the projection error $\E(T-\tau)^2$. At $h=p-2$ we have $(U-h)_+/r=j$, so the lemma gives $\E E_R^2\le2+(p-2)\gamma\le3$, which is~\eqref{eq:error}. It remains to control how much normalization amplifies this error.
Set $L_R=N(1-q^\top\widehat q)$. By~\eqref{eq:reduction}, $\E L_R=\sqrt\kappa\,\reg_R$. Since $\widehat q$ maximizes the inner product with $(T,j)$, we have $L_R\le E_R\|q-\widehat q\|\le2E_R$. Matching lengths before measuring direction gives a second inequality,
\[
 2N L_R=\|\beta-N\widehat q\|^2\le4 E_R^2 .
\]
The first bound yields the $\kappa^{-1/2}$ rate. The second gives $6/(|c|\kappa)$ since $N\ge|\tau|$. To cover all angles, use $\E(N-D)^2\le\E(m-M)^2\le2$. Then
\[
 D\E L_R\le \E[N L_R]+2\E[|N-D|E_R]\le6+2\sqrt6.
\]
Finally $D^2=\kappa-p\eta/(p+\eta)\ge\kappa^2/(\kappa+p)$. This gives the last rate in $\mathcal L_\kappa$ and completes the upper bounds in Theorem~\ref{thm:global}.

\begin{figure}[!t]
\centering
\includegraphics[width=\linewidth]{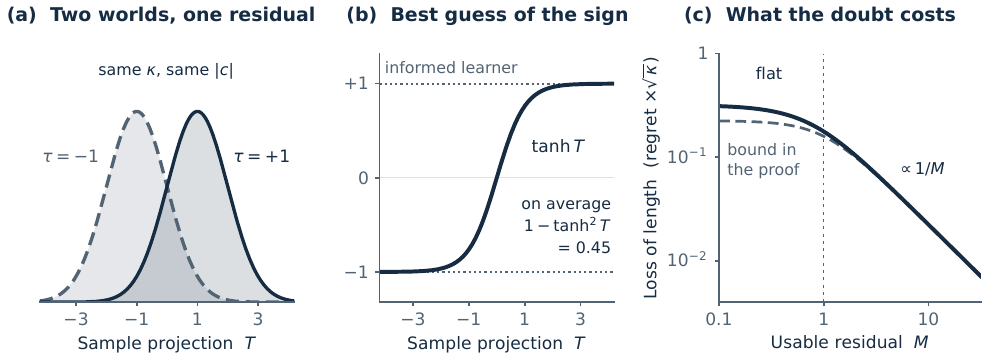}
\plotcaption[-12pt]{(a) Densities of $T$ for $\tau=\pm1$. (b) Posterior mean of $\tau$. (c) Expected loss of length (solid) and its lower bound (dashed) with $m$ fixed at $M$.}\label{fig:sign}
\end{figure}

\subsection{The lower bound with strength known}\label{app:signmix}

For $\kappa\ge1$ use the prior $\tau=\pm1$ from Section~\ref{sec:global} (Figure~\ref{fig:sign}). The ratio of the densities of $T$ is $\exp(2T)$, so $\E[\tau\mid T]=\tanh T$.
The Bayes rule points along the posterior mean $(\tanh T,m)$. Its average regret is
\[
 \frac1{\sqrt\kappa}\E\!\left[\sqrt{1+m^2}-\sqrt{\tanh^2 T+m^2}\right]
 \ge\frac{\E[1-\tanh^2 T]}{2\kappa V}.
\]
Indeed, the sum of the two roots is at most $2\sqrt{1+m^2}$. Use independence of $T$ and $m$, then Jensen's inequality and $\E\sqrt{1+m^2}=\sqrt\kappa V$.
Under this prior $T$ has density $e^{-1/2}\cosh(t)$ times the standard normal density. With $Z_0\sim\mathcal N(0,1)$,
\[
 \E[1-\tanh^2 T]=e^{-1/2}\E[\operatorname{sech}(Z_0)]
 \ge e^{-1/2}\E e^{-Z_0^2/2}=e^{-1/2}/\sqrt2>0.42,
\]
where $\cosh(t)\le e^{t^2/2}$. Equation~\eqref{eq:marchand} gives $\kappa V^2\le2+(\kappa-1)^2/(p+\kappa-1)\le2+\kappa^2/(p+\kappa)$. Thus the prior regret is at least
\[
 \frac{0.21}{\kappa V}\ge
 \frac{0.21}{\sqrt3}\min\left\{\kappa^{-1/2},\frac{\sqrt{p+\kappa}}{\kappa^{3/2}}\right\}
 \ge0.1\,\mathcal L_\kappa .
\]
The last step uses $(p+\kappa)/(d+\kappa)\ge4/5$ and $0.21\sqrt{4/15}>0.1$. For $\kappa<1$, use equal probabilities on $\pm\sqrt\kappa\,u$. The informed value is one and the best rule chooses the sign of $T$, giving regret $2\Phi(-\sqrt\kappa)>0.31$, where $\Phi$ is the standard normal distribution function. Under each prior, both $\kappa$ and $|c|$ are constant. The lower bound therefore holds even if the learner knows $\kappa$ and $|c|$.

\subsection{Testing a perfect source against a mixture}\label{app:testing}

\begin{figure}[!t]
\centering
\includegraphics[width=\linewidth]{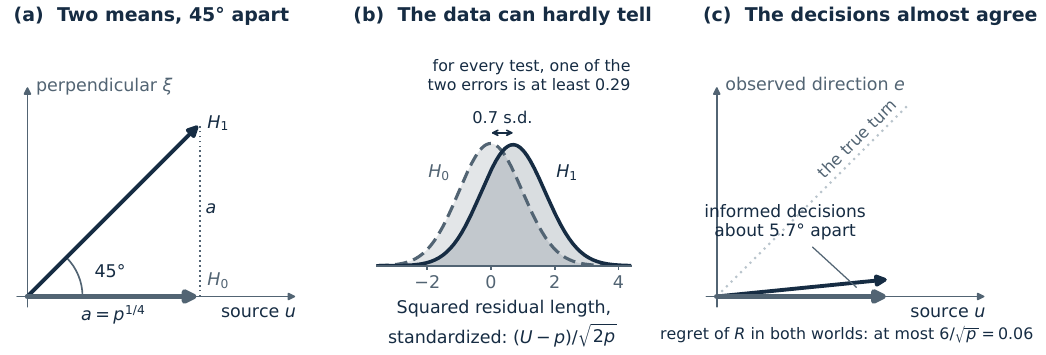}
\plotcaption[-9pt]{For $p=10^4$, (a) shows the true directions, (b) the densities of standardized $U$ and (c) the informed directions at the typical residual length.}\label{fig:worlds}
\end{figure}

Detecting a dense Gaussian signal \citep{baraud2002nonasymptotic,ingster2003nonparametric,collier2017minimax} can require much less data than estimating its direction \citep{aimoldin2026detecting}. Proposition~\ref{prop:test} asks how much regret a learner incurs while the signal is still hard to detect. Figure~\ref{fig:worlds} shows the two hypotheses for $p=10^4$.

\begin{proof}
Allow any common projection $a>0$ and squared residual length $\eta>0$ under the alternative. Denote the two laws by $\mathbb P_0,\mathbb P_\eta$ and their likelihood ratio by $\Lambda_\eta=d\mathbb P_\eta/d\mathbb P_0$. Averaging two independent directions $\xi,\xi'$ and integrating out the Gaussian noise gives
\begin{equation}\label{eq:overlap}
 \Lambda_\eta=\E_\xi\exp(\sqrt\eta\,\xi^\top X_\perp-\eta/2),\qquad
 \E_0\Lambda_\eta^2=\E_{\xi,\xi'}e^{\eta\xi^\top\xi'}\le e^{\eta^2/(2p)} .
\end{equation}
Indeed the odd moments of $\xi^\top\xi'$ vanish, and its $2k$th moment is $(2k-1)!!/[p(p+2)\cdots(p+2k-2)]\le(2k-1)!!/p^k$. At $\eta=\sqrt p$, total variation is at most $\sqrt{e^{1/2}-1}/2<0.41$. The larger error is at least half of one minus this distance. Apply~\eqref{eq:point} with $|c|\kappa=a\sqrt\kappa\ge\sqrt p$.
\end{proof}

\section{What knowledge of sign and strength buys}\label{app:sign}

The sign guarantee rules out the prior on opposite projections in Appendix~\ref{app:signmix}. After bounding the spherical mean, we derive an upper bound for nonnegative projections and compare two such projections for the lower bound. We then show that no single rule attains the resulting rate at every strength.

\subsection{Bounds for the spherical mean}

For $x>0$, tilt the uniform law on the unit sphere in $\R^p$ by the factor $\exp(x z_1)$ at a point $z$. Let $B_x$ be the first coordinate under this law and write $\E_x$ for expectation. As in Proposition~\ref{prop:oracle}, $A_p(x)=\E_x B_x$. We use
\begin{equation}\label{eq:bessel}
 \frac{x}{p/2+\sqrt{p^2/4+x^2}}\le A_p(x)\le\min\{1,x/p\},
 \qquad 0<A_p'(x)\le A_p(x)/x .
\end{equation}
Differentiation gives $A_p'(x)=\Var_x(B_x)$. Integration by parts using the untilted density proportional to $(1-B_x^2)^{(p-3)/2}$ gives
$(p-1)A_p(x)/x=1-\E_x B_x^2$. The law of $|B_x|$ is tilted by $\cosh(x|B_x|)$, so $\E_x B_x^2$ increases with $x$. Indeed its derivative is the covariance of $|B_x|^2$ and $|B_x|\tanh(x|B_x|)$, both increasing functions. Hence $A_p(x)/x$ decreases from $1/p$ and $A_p'\le A_p/x$. Substituting into $A_p'=1-A_p^2-(p-1)A_p/x$ proves the lower bound, a classical Bessel ratio inequality \citep{amos1974computation}.

\subsection{Proof of Corollary~\ref{cor:sign}}\label{app:signproof}

For $d\ge100$ the lower and upper bounds are $0.009\,\mathcal L^+_\kappa$ and $11\,\mathcal L^+_\kappa$, respectively.

\paragraph{When to follow the source.}
For $c\ge0$, returning $u$ costs $V-c\le\E m/\sqrt\kappa\le\sqrt{\kappa/p}$ by~\eqref{eq:first}. For $\kappa\le\sqrt d$ this is at most $1.06\,\mathcal L_\kappa^+$ when $d\ge100$. For $\kappa>\sqrt d$ use $R$. The third term of~\eqref{eq:point} is at most $11\sqrt{\kappa+d}/\kappa^{3/2}$. The second term is at most $2\sqrt{3.3}\sqrt{\kappa/(\kappa+d)}$ since $\kappa+d\le1.1\kappa^2$. Together these give the claimed upper bound.

\paragraph{Lower bound from two angles.}
Let $\delta=\min\{1/2,1/\sqrt\kappa\}$ and $\rho=\sqrt{1-\delta^2}$. Compare uniform mixtures at $c_0=0$ and $c_1=\delta$, with residual lengths $\ell_0=\sqrt\kappa$ and $\ell_1=\rho\sqrt\kappa$. Denote their joint data densities by $f_0,f_1$, and set $y=\rho A_p(\ell_1 r)$. At the same observation their informed directions are $q_0=(0,1)$ and $q_1=(\delta,y)/\sqrt{\delta^2+y^2}$. Both weights $Q_i$ are at least $y$ by monotonicity of $A_p$. By~\eqref{eq:reduction}, averaging with equal weights gives a lower bound on the worst regret of
\[
 \frac18\int y\|q_0-q_1\|^2\min(f_0,f_1)
 \ \ge\ \frac1{16}\int\min\{y,\delta^2/y\}\min(f_0,f_1).
\]
Here $\sum_i\|w-q_i\|^2\ge\|q_0-q_1\|^2/2$ and the squared distance dominates the squared difference in the first coordinate.

Consider the event $\mathcal E=\{|U-p-\ell_1^2|\le3(p+\ell_1^2)/4\}$. Its complement under the second mixture has probability at most $64/(9p)\le0.072$ by Chebyshev's inequality. The two laws of $T$ have overlap at least $2\Phi(-1/2)>0.617$. The residual laws have total variation distance at most $2\Phi((\ell_0-\ell_1)/2)-1<0.107$, by mixing conditional Gaussian laws with the same $\xi$ and using $\ell_0-\ell_1=\sqrt\kappa\,\delta^2/(1+\rho)\le0.268$. Since the minimum of two products dominates the product of the minima,
\[
 \int_{\mathcal E}\min(f_0,f_1)\ge0.617(1-0.072-0.107).
\]
Put $y_*=\ell_1/\sqrt{p+\ell_1^2}$. On $\mathcal E$,~\eqref{eq:bessel} gives $y_*/2\le A_p(\ell_1r)\le2y_*$. For the lower bound substitute $x=\ell_1\sqrt{p+\ell_1^2}/2$ in the increasing lower envelope, whose denominator there is at most $p+\ell_1^2$. For the upper bound use $1$ if $\ell_1^2\ge p/3$, and $x/p$ otherwise, since $\ell_1r/p\le\sqrt{7/4}(1+\ell_1^2/p)y_*$. Thus
\[
 y\ge\tfrac38\sqrt{\kappa/(\kappa+d)},\qquad
 \delta^2/y\ge\tfrac12\delta^2\sqrt{(\kappa+p)/\kappa}.
\]
For $\kappa\ge4$ the latter exceeds $0.49\sqrt{\kappa+d}/\kappa^{3/2}$. For $\kappa<4$ it exceeds $0.6$. The desired constant follows from $0.617(1-0.072-0.107)(3/8)/16>0.009$.

\paragraph{Why the strength matters.}
If a single rule attained $O(\mathcal L_\kappa^+)$ for all $\kappa$ at $c\ge0$, taking $\kappa\downarrow0$ at $c=1$ would force its mean alignment with $u$ to tend to one. Gaussian laws converge in total variation to the zero-mean law, so the rule would return $u$ almost surely there. Absolute continuity then forces the same decision at every mean. At $c=0$ and fixed $p$, $V\to1$ as $\kappa\to\infty$ by~\eqref{eq:first}, contradicting $\mathcal L_\kappa^+\to0$.

\section{The local minimax price}\label{app:local}

We prove Theorem~\ref{thm:local} in Appendix~\ref{app:common}. The upper bound combines one pointwise estimate per rule. Equation~\eqref{eq:pointR} in Appendix~\ref{app:gain} treats $R$, equation~\eqref{eq:pointK} in Appendix~\ref{app:strength} treats $R_\kappa$, and Lemma~\ref{lem:angle} in Appendix~\ref{app:angle} treats $R_c$. For the lower bound we apply Lemma~\ref{lem:path} along one path for each learner.
We use the same radial identity to approximate the error of $R$ and to control the information in the lower bound. Throughout this appendix $C$ denotes an absolute constant that can change from line to line. Write $\|B\|_k=(\E\|B\|^k)^{1/k}$ for a random scalar or vector $B$. Constants $C_k$ depend only on the fixed moment order $k$.

\subsection{The score of the residual energy}\label{app:score}

Use the fixed model $X_\perp=\ell e_1+Z$ of Appendix~\ref{app:moments}. For $i\ge2$ shift the mean by $x e_i$. The second derivative at zero of the expectation of any bounded function of $U$ can be calculated in two ways. Differentiating the Gaussian density gives the factor $Z_i^2-1$. The noncentrality changes from $\eta$ to $\eta+x^2$, so the same derivative gives the factor $2S$. Together with the calculation leading to~\eqref{eq:rm}, this proves
\[
 \E[Z_1\mid U]=2\ell S,\qquad
 \E[Z_i^2-1\mid U]=2S\quad(i\ge2).
\]
Define $\Delta_U=\E[Z_1^2-1-Z_1/\ell\mid U]$. Conditioning the expansion
$U-b^2=2\ell Z_1+\sum_{i=1}^p(Z_i^2-1)$ on $U$ gives $U-b^2=s^2 S+\Delta_U$. Also $\E[(U-b^2)S]=\E[(U-b^2)Z_1]/(2\ell)=1$. Hence $\Delta_U$ is orthogonal to $U-b^2$. This proves~\eqref{eq:score}. For the Fisher information $\mathcal I_U(\eta)=\E S^2$ in $U$ about $\eta$, it gives
\begin{equation}\label{eq:info}
 0\le s^2 \mathcal I_U(\eta)-1=\E \Delta_U^2/s^2\le (2+1/\eta)/s^2 .
\end{equation}
The last inequality follows by conditional Jensen from the definition of $\Delta_U$.

Put $H=(U-b^2)/s$. For $M\ge1$ and each fixed $k\ge1$ we have
\begin{equation}\label{eq:mom}
 \|H\|_k+\|\Delta_U\|_k+\|sS\|_k+\|r-b\|_k+\|m-M\|_k+\|j-M\|_k\le C_k .
\end{equation}
Indeed, in the $2l$th moment of $\sum_i(Z_i^2-1)$ only terms with at most $l$ different indices survive, giving $O_l(p^l)$. Since $s^2\ge2p$ and $s\ge2\ell$, this bounds the moments of $H$. Use conditional Jensen for $\Delta_U$, observing that $1\le M\le\ell\le b$, then~\eqref{eq:score} for $sS$. Next,
\[
 |r-b|\le2|H|,\qquad |\Theta^\top e-M|\le|r-b|+|Z_1| .
\]
The second inequality follows by multiplying by $b$, using $r\Theta^\top e=\eta+\ell Z_1$ and $|\Theta^\top e|\le\ell$. Take conditional expectation to handle $m$. Finally $j$ is 2-Lipschitz in $r$ with $j(b)=M+2/b$. This proves~\eqref{eq:mom}.

\subsection{How accurately the rule follows the informed direction}\label{app:gain}

Let $M\ge1$ and $\psi=j-m$. By~\eqref{eq:score} and $1-2\eta/s^2=2b^2/s^2$,
\[
 \frac rb\,\psi=\sigma H+
 \frac{2+(2\eta/s^2)\Delta_U+(p-2-U)_+}{b}.
\]
The left side differs from $\psi$ in $L^2$ by at most $\|r-b\|_4\|\psi\|_4/b\le C/b$. The positive part divided by $b$ is bounded by $2|H|\ind_{\{|H|>M/2\}}$, since $\eta/s\ge M/2$. Its $L^2$ norm is at most $4\|H\|_4^2/M$. Thus
\begin{equation}\label{eq:psi}
 \|\psi-\sigma H\|_2\le C/M .
\end{equation}
We now normalize. Write $x_*=(\tau,M)$, $t=(-M,\tau)/D$ and $\mathcal N_1(x)=x/\|x\|$ with an arbitrary unit value at zero. We treat coordinate pairs as column vectors. For any displacement $y$,
\begin{equation}\label{eq:normalize}
 \left\|\mathcal N_1(x_*+y)-\mathcal N_1(x_*)-\frac{tt^\top y}{D}\right\|
 \le C\frac{\|y\|^2}{D^2},\qquad
 \|\mathcal N_1(x_*+y)-\mathcal N_1(x_*)\|\le2\|y\|/D .
\end{equation}
The first bound follows from the second derivative on $\|y\|\le D/2$ and the bound $2+\|y\|/D$ outside. The second follows from the triangle inequality.
Apply both bounds at $y=(T-\tau,j-M)$ and $y=(0,m-M)$. By~\eqref{eq:mom} both have bounded fourth moments. With $B_R=D(\widehat q-q)$ and $Z_*=(T-\tau,H)$, equation~\eqref{eq:psi} gives
\[
 \|B_R-t(v^\top Z_*)\|_2\le C/M,\qquad
 \|B_R\|_4+\|N-D\|_4\le C .
\]
Since $Z_*$ is centered with identity covariance, $\E\|B_R\|^2=\|v\|^2+O(1/M)$. The error from replacing $N/D$ by one is at most $\|N-D\|_2\|B_R\|_4^2/D$. Using~\eqref{eq:reduction},
\[
 2\sqrt\kappa D\,\reg_R=\E[(N/D)\|B_R\|^2]=\|v\|^2+O(1/M).
\]
Since $1\le\|v\|^2\le2$, this proves $|\reg_R/P-1|\le C/M$ for $M\ge1$. At every $\eta>0$,~\eqref{eq:point} also gives $\reg_R\le11/(\sqrt\kappa D)\le22P$. The rule $R$ commutes with rotations that fix $u$, so its regret does not depend on $\xi$ and is nonnegative. Hence $|\reg_R/P-1|\le21$ when $M<1$. Together these give
\begin{equation}\label{eq:pointR}
 \big|\reg_R/P-1\big|\le C/(1+M)\qquad(\eta>0).
\end{equation}

\paragraph{Gain over the source line.}
For $\eta>0$ we have $m>0$ almost surely, hence $V>|c|$. Put $\rho=|\tau|/D$. By Appendix~\ref{app:moments}, $|V-D/\sqrt\kappa|\le1/(\sqrt\kappa D)$. Rationalizing $D-|\tau|$ before bounding the relative error gives
\[
 V-|c|=\frac{M^2}{\sqrt\kappa(D+|\tau|)}(1+\Delta),
 \qquad |\Delta|\le\frac{1+\rho}{M^2}.
\]
Since $\sigma^2=1+p/(p+2\eta)$, division of \eqref{eq:pointR} by this gain gives, uniformly as $M\to\infty$,
\[
 \frac{\reg_R}{V-|c|}
 =\frac{1+\rho}{2M^2}
   \left(1+\frac{p\rho^2}{p+2\eta}\right)(1+O(M^{-1})).
\]
The coefficient of $M^{-2}$ lies between $1/2$ and $2$. At $|c|=1$ the informed learner has no gain over the correctly oriented source, so this fraction is undefined.

\subsection{Uniform control in the neighborhood}

In the neighborhood $\mathcal U_W$ of Section~\ref{sec:local}, assume $z=(1+W)/M_0$ is smaller than a sufficiently small absolute constant. Since $s_0/\eta_0\le2/M_0$, we have $|\eta/\eta_0-1|\le2W/M_0$, so $\eta>0$ throughout. Each of $b,s,M,\ell,\sigma$ differs from its central value by a relative $O(W/M_0)$. Also $|D-D_0|\le W+|M-M_0|\le CW$. The same norm comparison for $(\tau,\ell)$ gives $\sqrt{\kappa/\kappa_0}=1+O(W/M_0)$, since $\sqrt{\kappa_0}\ge M_0$. Consequently $\|v-v_0\|\le CW/M_0$ and $P/P_0=1+O(W/M_0)$. No division by $\tau_0$ is needed.

Use $\E_h$ and $\|\cdot\|_{k,h}$ for moments at fixed parameters $(\tau,\eta)$ under the uniform mixture over $\xi$. The subscript anticipates Appendix~\ref{app:path}, where a scalar $h$ indexes the parameters. By~\eqref{eq:mom} and $|N-D|\le|m-M|$,
\begin{equation}\label{eq:control}
 \|N/D_0-1\|_{k,h}+\|r/b_0-1\|_{k,h}\le C_k z .
\end{equation}

\subsection{The derivative at fixed data}\label{app:derivative}

Write $\dot m=\partial_\eta m(\eta,r)$ at fixed $r$. In the fixed model of Appendix~\ref{app:moments}, $A_p'(\ell r)$ is the conditional variance of $e_1^\top e$ given $U$. Using $r e_1^\top e=\ell+Z_1$ when differentiating $\ell A_p(\ell r)$ yields
\[
 2r\dot m=1+\ell^{-1}\E[Z_1\mid U]+\Var(Z_1\mid U).
\]
The right side has bounded moments of every fixed order by conditional Jensen. Since $\E\Var(Z_1\mid U)=1-4\eta \mathcal I_U(\eta)$, we obtain the exact means
\begin{equation}\label{eq:means}
 \E_h[rm]=\eta,\qquad \E_h[r\dot m]=1-2\eta \mathcal I_U(\eta).
\end{equation}
This is why the multiplier $g=r/b_0$ is useful. It is fixed when differentiating in $h$, and~\eqref{eq:means} and~\eqref{eq:info} give
\begin{equation}\label{eq:deriv}
 \|g s_0\dot m\|_{k,h}\le C_k,\quad
 \E_h[gm]=M_0+O(W),\quad
 \E_h[g s_0\dot m]=\sigma_0+O(z).
\end{equation}
The first bound restates the moment bound for $r\dot m$. The second uses $|\eta-\eta_0|\le Ws_0\le2Wb_0$. For the last relation use $\mathcal I_U(\eta)=s^{-2}+O(s^{-4})$, the bound $|\eta/s^2-\eta_0/s_0^2|\le CW/s_0$, which follows from $0\le d(\eta/s^2)/d\eta=2p/s^4\le s^{-2}$, and
$(s_0/b_0)(1-2\eta_0/s_0^2)=2b_0/s_0$.

\begin{figure}[!t]
\centering
\includegraphics[width=.55\linewidth]{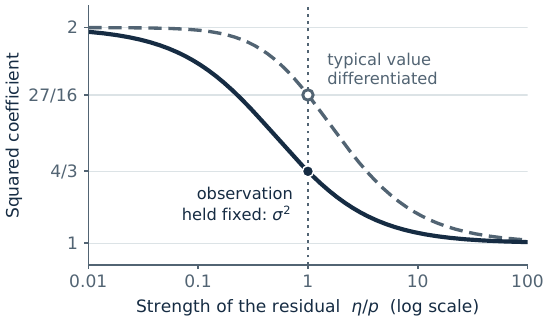}
\plotcaption{Squared sensitivities from $m$ at fixed $r$ (solid) and its typical value $M$ (dashed).}\label{fig:fixedobs}
\end{figure}

Figure~\ref{fig:fixedobs} compares $\sigma^2$ with the squared coefficient obtained by differentiating the typical value $M=\eta/\sqrt{p+\eta}$ instead. With $x=\eta/p$,
\[
 \sigma^2=\frac{2(1+x)}{1+2x},\qquad
 \left(s\,\frac{dM}{d\eta}\right)^2=\frac{(1+2x)(2+x)^2}{2(1+x)^3}.
\]
The ratio of the second to the first is $[1+x/(2(1+x)^2)]^2\le81/64$, with equality only at $x=1$.

\subsection{A lower bound along a path}\label{app:path}

We prove the lower bounds by moving along paths on which the learner receives a constant value of the extra information. Let $z$ be smaller than a sufficiently small absolute constant. The estimates~\eqref{eq:control} and~\eqref{eq:deriv} hold throughout $\mathcal U_{2W}$ with $2z$ in place of $z$, by the same arguments. A path is a continuously differentiable map $h\mapsto(\tau(h),\eta(h))$ on $[-W,W]$ whose values are parameters allowed in $\mathcal U_{2W}$. Its velocity in noise coordinates and its sensitivity are
\[
 a(h)=\big(\tau'(h),\,\eta'(h)/s_0\big),\qquad
 \varphi(h)=\frac{-a_1\eta+a_2s_0\tau\,(1-2\eta \mathcal I_U(\eta))}{b_0},
\]
with $\tau$, $\eta$ and $a$ evaluated at $h$. To first order $\varphi=D\,v^\top a$, the projection in~\eqref{eq:hintprice}.

\begin{lemma}[Lower bound along a path]\phantomsection\label{lem:path}
Let $M_0\ge C_*(1+W)$ and $z=(1+W)/M_0$. Suppose that $\|a(h)\|^2\le1+C_0z$ and $|\varphi(h)|\ge\Psi_*>0$ for all $|h|\le W$. Let $\mathcal A$ contain all $\mu$ whose parameters lie on the path, with every residual direction. Then
\begin{equation}\label{eq:pathbound}
 \inf_{\widehat u}\sup_{\mu\in\mathcal A}\reg_{\widehat u}(\mu)
 \ge\frac{\Psi_*^2}{2\sqrt{\kappa_0}\,D_0^3}\,\frac{W^2}{W^2+\pi^2}\,(1-Cz).
\end{equation}
Here $C_*$ and $C$ depend only on $C_0$.
\end{lemma}

\begin{proof}
Give $h$ the density $W^{-1}\cos^2(\pi h/(2W))$ on $[-W,W]$ and $\xi$ the uniform law. Let $\E$ now include this prior and write $\partial=d/dh$. Under the mixture $e$ is uniform and independent of $(T,U)$. With respect to its uniform probability measure and Lebesgue measure in the remaining coordinates, the joint density $f$ of $h$ and the data has logarithmic derivative
\[
 \partial\log f=L_*+B_*,\qquad
 L_*=a_1(T-\tau)+a_2s_0 S,\qquad B_*=-\frac\pi W\tan\frac{\pi h}{2W}.
\]
On the path $M\ge M_0/2\ge1$, so $\eta=Mb\ge1$, and $s=s_0(1+O(z))$. By independence and~\eqref{eq:info}--\eqref{eq:mom}, $\E_h L_*=0$, $\E_h L_*^2=a_1^2+a_2^2s_0^2\mathcal I_U(\eta)\le1+Cz$ and $\|L_*\|_{4,h}\le C$. The prior score has mean zero and variance $\E B_*^2=\pi^2/W^2$.

\paragraph{The weighted second moment.}
Put $J(x,y)=(-y,x)$, $g=r/b_0$ and $Q_*=D_0/\sqrt{\kappa_0}$, and let
\[
 G=\frac{gN}{D_0^2}\,J\beta,\qquad F=G(L_*+B_*)+\partial G .
\]
The two factors of $N$ in the length of $G$ remove the inverse weight near small $N$. Specifically,
\begin{align*}
 H_G=\frac{Q_*}{Q}\|G\|^2
 &=g^2\sqrt{\kappa/\kappa_0}\,(N/D_0)^3,\\
 \frac{Q_*}{Q}\|\partial G\|^2
 &\le\frac4{D_0^2}\sqrt{\kappa/\kappa_0}\,(N/D_0)\|g\partial\beta\|^2 .
\end{align*}
The second line uses $|\partial N|\le\|\partial\beta\|$ and $\partial\beta=(a_1,a_2s_0\dot m)$. By~\eqref{eq:control}--\eqref{eq:deriv} and H\"older's inequality, $\|H_G-1\|_{2,h}\le Cz$ and $\E_h[(Q_*/Q)\|\partial G\|^2]\le C/D_0^2$. For the first bound, expand the product of the five random factors around one and use their tenth moments. The deterministic factor $\sqrt{\kappa/\kappa_0}$ is $1+O(z)$.
Condition on $h$ before applying Cauchy--Schwarz, so $B_*$ is a number. We have
\[
 |\E_h[(H_G-1)(L_*+B_*)^2]|
 \le Cz\|L_*+B_*\|_{4,h}^2\le C'z(1+B_*^2).
\]
This uses just the second moment of the prior score after averaging. The triangle inequality in weighted $L^2$ and $1/D_0\le z$ now give
\begin{equation}\label{eq:denom}
 \E[(Q_*/Q)\|F\|^2]\le
 \left(\sqrt{(1+\pi^2/W^2)(1+Cz)}+C/D_0\right)^2
 \le(1+\pi^2/W^2)(1+C'z).
\end{equation}

\paragraph{Integration by parts.}
For fixed data with $r>0$, $N>0$ along the path. The product $fG$ is continuously differentiable in $h$ on $(-W,W)$ and vanishes at $\pm W$. Integrating $\partial(fG)$ gives $\E[w^\top F]=0$ for the projected coordinates $w$ of any decision, since the observed decision is fixed in this differentiation. Interchanging integrals is justified by~\eqref{eq:denom}, $Q\le1$ and $\|w\|\le1$. Orthogonality gives $-q^\top F=G^\top\partial q=g\,(J\beta)^\top\partial\beta/D_0^2$, where $(J\beta)^\top\partial\beta=-a_1m+a_2s_0\tau\dot m$. By the exact means~\eqref{eq:means}, $\E_h[g\,(J\beta)^\top\partial\beta]=\varphi(h)$. Since $\varphi$ is continuous and never zero, it has a constant sign. Hence
\[
 \big|\E[(w-q)^\top F]\big|=\frac{|\E\,\varphi(h)|}{D_0^2}\ge\frac{\Psi_*}{D_0^2}.
\]
By~\eqref{eq:reduction} and Cauchy--Schwarz with weight $Q/Q_*$,
\[
 \sup_{\mathcal A}\reg_{\widehat u}
 \ge\frac12\E[Q\|w-q\|^2]
 \ge\frac{Q_*}{2D_0^4}\,
       \frac{\Psi_*^2}{(1+\pi^2/W^2)(1+C'z)} .
\]
This is~\eqref{eq:pathbound}.
\end{proof}

\subsection{A common neighborhood for all three learners}\label{app:common}

\begin{figure}[!t]
\centering
\includegraphics[width=\linewidth]{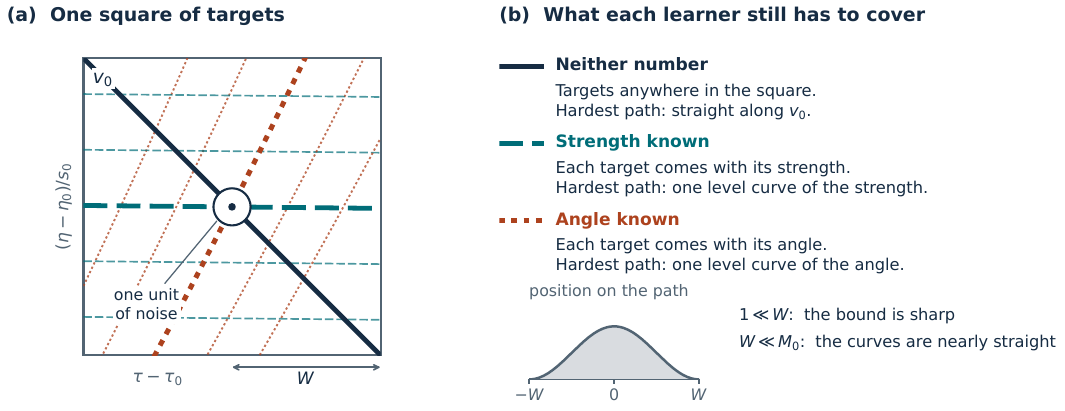}
\plotcaption{(a) Thick lines mark the three paths through the center at $\kappa=10^6$, $y=1/2$, with $p=10^8$ and $W=8$. (b) The density gives the position $h$ along each path.}\label{fig:square}
\end{figure}

For any $W>0$, put $B_W=W^2/(W^2+\pi^2)$, $z=(1+W)/M_0$ and $\lambda_I=\sqrt{r_I}$. Use the same $\mathcal U_W$ for every learner and write $\mathfrak E_I(\mathcal U_W)$ for the supremum of the regret of $R_I$ on that square. We prove the following finite-width form of Theorem~\ref{thm:local} under the condition $M_0\ge C_*(1+W)$.
\begin{equation}\label{eq:common}
 B_W(\lambda_{I,0}-Cz)_+^2
 \le\frac{\mathfrak R_I(\mathcal U_W)}{P_0}
 \le\frac{\mathfrak E_I(\mathcal U_W)}{P_0}
 \le(\lambda_{I,0}+Cz)^2 .
\end{equation}
Both constants are absolute. In particular, when the center has $c_0=0$, the rule given the angle has regret at most $C'z^2 P_0$ throughout the square. The regret is exactly zero at the center, where the disclosed angle fixes $\tau=0$. Figure~\ref{fig:square} shows the square and one path for each learner.

\paragraph{Upper bound on every level set at once.}
For every target with $M\ge1$, the three pointwise estimates give
\begin{equation}\label{eq:amplitude}
 \big|\sqrt{\reg_{R_I}/P}-\lambda_I\big|\le C/M.
\end{equation}
For $R$ and $R_\kappa$, use~\eqref{eq:pointR} and~\eqref{eq:pointK}, respectively, with $|\sqrt x-1|\le|x-1|$ for $x\ge0$. For $R_c$ at $\tau\ne0$, divide Lemma~\ref{lem:angle} with $K=1$ by $D\|v\|=\sqrt{M^2+\sigma^2\tau^2}$. The leading term becomes $\lambda_c$ by Lemma~\ref{lem:geo}(a). For $|\tau|\le M$ the error is at most $C/M$. For $|\tau|\ge M$ it is at most $C(1/|\tau|+1/b)\le 2C/M$. At $\tau=0$ both terms on the left vanish for $R_c$.

In the square, each of $(-M,\sigma\tau)$, $(s,-2\tau)$ and $(\tau,\sigma M)$ differs from its central vector by at most $CW/M_0$ times the norm of that central vector. Indeed the positive scales $s,\sigma,M$ change by relative $O(W/M_0)$, $|\tau-\tau_0|\le W$ and all three central norms are at least $M_0$. Normalizing the vectors gives unit vectors within $O(W/M_0)$ of their central values. The same bound holds for the change in the absolute inner products $\lambda_I$. Consequently~\eqref{eq:amplitude}, $M\ge M_0/2$ and $P/P_0=1+O(W/M_0)$ give the upper bound in~\eqref{eq:common}. The formulas for the three rules are measurable in the data and the revealed value. Each rule therefore works on the whole square even though the revealed value varies with the target.

\paragraph{Lower bound on one level set.}
We can restrict the square to a path through the center with constant extra information and allow all residual directions along it. Put $L_0=\sqrt{\tau_0^2+\sigma_0^2 M_0^2}$, the normalizing factor of $a_{c,0}$. Choose the starting direction $a_*=(a_{*,1},a_{*,2})$ and the coefficient $B$ from
\[
\begin{array}{c|cc}
 I & a_* & B\\ \hline
 \emptyset & v_0/\|v_0\|&0\\
 \kappa & a_{\kappa,0} & -a_{*,1}^2/s_0\\
 c & a_{c,0} & \eta_0/(s_0 L_0^2)
\end{array}.
\]
Let $\gamma=(1+W/(2M_0))^{-1}$. For $|h|\le W$, set $l=\gamma h$ and take
\begin{equation}\label{eq:paths}
 (\tau(h)-\tau_0,(\eta(h)-\eta_0)/s_0)=l a_*+(0,Bl^2).
\end{equation}
The first path is a line segment. On the second, $s_0a_{*,2}=-2\tau_0 a_{*,1}$, so $\eta(h)=\kappa_0-\tau(h)^2$. On the third, $s_0\sigma_0 M_0=2\eta_0$ gives
\[
 \tau(h)=\tau_0(1+l/L_0),\qquad \eta(h)=\eta_0(1+l/L_0)^2 .
\]
Since $L_0\ge M_0>W$, the multiplier is positive. The signed cosine stays fixed, including when $\tau_0=0$.

All three rows satisfy $|B|\le1/(2M_0)$. For the second use $s_0\ge2M_0$. For the third, $L_0^2\ge4\eta_0^2/s_0^2$ gives $B\le s_0/(4\eta_0)\le1/(2M_0)$. Thus each coordinate in~\eqref{eq:paths} has magnitude at most $|l|+l^2/(2M_0)\le |h|$. All paths fit inside $\mathcal U_W$. Their velocities $a(h)$ satisfy $\|a(h)-a_*\|\le1-\gamma+2|B|W\le3W/(2M_0)$.
By~\eqref{eq:means} and~\eqref{eq:deriv}, the sensitivity in Lemma~\ref{lem:path} is
\[
 \varphi(h)=-a_{*,1}M_0+a_{*,2}\sigma_0\tau_0+O(W+zD_0)
 =D_0\big(v_0^\top a_*+O(z)\big).
\]
Here $|\tau-\tau_0|\le W$, $|\tau_0|\le D_0$ and $W\le zD_0$. In each row $|v_0^\top a_*|=\|v_0\|\lambda_{I,0}$. Since $\|v_0\|\ge1$, we can use $\Psi_*=D_0\|v_0\|(\lambda_{I,0}-C_1 z)$ whenever this is positive. Otherwise nonnegativity of the supremum gives the required lower bound. Substituting in~\eqref{eq:pathbound} gives
\[
 \mathfrak R_I(\mathcal U_W)/P_0\ge
 B_W(1-C_2z)(\lambda_{I,0}-C_1z)_+^2
 \ge B_W(\lambda_{I,0}-C_3z)_+^2
\]
for sufficiently large $C_*$. This proves~\eqref{eq:common}. Since $1-B_W\le\pi^2/W^2$ and $\lambda_{I,0}\le1$, Theorem~\ref{thm:local} follows.

\paragraph{Fractions of the actual minimax regret.}
For $W\ge1$ and $C_*$ sufficiently large,~\eqref{eq:common} gives
\[
 \frac{\mathfrak R_\emptyset(\mathcal U_W)}{P_0}\ge\frac{1}{4(1+\pi^2)}.
\]
Each ratio $\rho_I=\mathfrak R_I(\mathcal U_W)/\mathfrak R_\emptyset(\mathcal U_W)$ lies in $[0,1]$ since information can be ignored. By~\eqref{eq:local}, $\rho_I=r_{I,0}+O(z+W^{-2})$. Since $|\mathcal F'(x)|=|(1-3x)(1+x)|/(1+3x)^2\le1$ for $0\le x\le1$,~\eqref{eq:frontier} at the center gives
\[
 \rho_c\le\mathcal F(\rho_\kappa)+C(z+W^{-2}).
\]
In particular $W=M_0^{1/3}$ gives an error of order $M_0^{-2/3}$. Appendix~\ref{app:geo} shows that every point of the limiting boundary is attainable.

\subsection{How far the central price applies}\label{app:width}

When the neighborhood is wide, its weakest signals can determine the worst case. The following example shows why the error in Theorem~\ref{thm:local} depends on $W/M_0$.

\begin{corollary}[Width of the neighborhood]\label{cor:width}
Fix $p\ge3$, set $\tau_0=0$, and let $\eta_0\to\infty$. If $W/M_0\to\alpha\in(0,1/2)$, the two ratios in~\eqref{eq:common} for $I=\emptyset$ converge to $1/(1-2\alpha)$. If $M_0^{1/3}\ll W\ll M_0$, both equal $1+(2+o(1))W/M_0$.
\end{corollary}

\begin{proof}
Let $\eta_-=\eta_0-Ws_0$. For $W/M_0\to\alpha\in(0,1/2)$, $s_0/b_0\to2$ implies $\eta_-/\eta_0\to1-2\alpha$. Throughout the rectangle $M$ tends uniformly to infinity. Since $p$ is fixed, $D^2=\kappa-p\eta/(p+\eta)$ and $\sigma^2=1+p/(p+2\eta)$ imply $P=(1+O(1/\eta_0))/(2\kappa)$ uniformly. The smallest $\kappa$ occurs at $\tau=0,\eta=\eta_-$. Equation~\eqref{eq:pointR} therefore gives the upper limit $1/(1-2\alpha)$.

For the lower bound choose $W_1=M_0^{1/3}$ and an inner center $(0,\eta_1)$ with $\eta_1=\eta_-+W_1s_0$. Since $W_1<W$ eventually and $s_1\le s_0$, the rectangle of half-width $W_1$ about this center lies inside the original one. Its $M_1$ is asymptotic to $\sqrt{1-2\alpha}\,M_0$. Apply~\eqref{eq:local} to this inner rectangle. Its minimax regret is at least $(1-o(1))P_1$, where $P_1/P_0\to1/(1-2\alpha)$. This proves the first assertion.

For $M_0^{1/3}\ll W\ll M_0$, the same upper bound uses $\eta_0/\eta_-=1+(2+o(1))W/M_0$, with pointwise relative error $O(1/M_0)$. In the lower bound, moving the inner center away from the edge and applying~\eqref{eq:local} costs relative order $W_1/M_0+W_1^{-2}=O(M_0^{-2/3})=o(W/M_0)$. This proves the second assertion.
\end{proof}

\section{The two rules and the fractions of regret they leave}\label{app:hint}

We derive the sharp bound~\eqref{eq:frontier} and prove the pointwise estimates used in Appendix~\ref{app:common}. When $P_I/P$ is small, a bound on the scale $P$ can hide differences between the rules. We therefore also give relative bounds on the arc of constant strength and on the ray of constant angle.
For the calculations define
\[
 \varpi=\frac p{p+2\eta},\qquad
 \iota=\sqrt{1+4\tau^2/s^2},\qquad
 \iota_c^{-1}=\frac{|\tau|}{\sqrt{\tau^2+\sigma^2 M^2}} .
\]
For $0<|c|<1$, $\zeta=\eta/\tau^2$ and $\iota_c^2=1+4\zeta\eta/s^2$. At $c=0$ we use only the reciprocal, which is zero. By the geometry below,
\[
 P_\kappa=\frac{\Psi_\kappa^2}{2\sqrt\kappa D^3},\qquad
 P_c=\frac{\Psi_c^2}{2\sqrt\kappa D^3},\qquad
 \Psi_\kappa=\frac{M+2\sigma\tau^2/s}{\iota},\qquad
 \Psi_c=\frac{M\varpi}{\iota_c}.
\]
Write $\delta=T-\tau$ and $\bar\Psi_\kappa=\iota\Psi_\kappa=M+2\sigma\tau^2/s$. Recall $H=(U-b^2)/s$, $1-2\eta/s^2=\sigma^2/2$ and $\sigma^2=1+\varpi$.

\subsection{The sharp relation between the two prices}\label{app:geo}

\begin{lemma}[Sharp relation between regret fractions]\label{lem:geo}
For $\eta>0$ the following identities and bounds hold.
\par\emph{(a)} $D\,v^\top a_\kappa=-\Psi_\kappa$ and $D|v^\top a_c|=\Psi_c$.
\par\emph{(b)} $\Psi_\kappa\ge M$ and $(1+|\tau|/b)M\le(1+\sqrt2)\Psi_\kappa$.
\par\emph{(c)} $|c|\,M\varpi\le\Psi_c\le M\varpi\le M$ and $M\varpi<\sqrt p/4$.
\par\emph{(d)} $(1-\varpi^2)P\le P_\kappa\le P$ and $P_c\le\varpi^2P_\kappa\le\varpi^2P$.
\par\emph{(e)} For $0<|c|<1$,
\[
 \frac{P_c}{P}=\frac{\varpi^2}{(1+\sigma^2\tau^2/M^2)(1+\sigma^2M^2/\tau^2)}
 \le\left(\frac{\varpi}{2+\varpi}\right)^2\le\frac19 ,
\]
with equality in the first bound exactly when $\tau^2=M^2$.
\par\emph{(f)} The fractions $r_c$ and $r_\kappa$ obey~\eqref{eq:frontier}. For every $u_0\in(0,1)$ the supremum of $r_c$ over dimensions and targets with $r_\kappa=u_0$ equals $\mathcal F(u_0)$.
\end{lemma}
\begin{proof}
(a) Substitute the two tangents into the inner products. In particular
$Dv^\top a_c=(\sigma^2-1)M\tau/\sqrt{\tau^2+\sigma^2M^2}$. Its absolute value is $M\varpi/\iota_c$. For either tangent $a$, the remaining price is $(Dv^\top a)^2/(2\sqrt\kappa D^3)$.

(b) Since $\sigma\ge1\ge M/s$, $\bar\Psi_\kappa^2\ge M^2+4M\sigma\tau^2/s\ge M^2\iota^2$. If $2|\tau|\le s$ then $|\tau|M/b\le sM/(2b)\le M\le\Psi_\kappa$. If $2|\tau|\ge s$ then $\iota\le2\sqrt2|\tau|/s$, so $\Psi_\kappa\ge\sigma|\tau|/\sqrt2\ge|\tau|M/(\sqrt2\,b)$.

(c) At $c=0$ we have $\Psi_c=0$. Otherwise $\zeta\tau^2=\eta$ gives $\iota_c^2=1+4\zeta\eta/s^2\le1+\zeta=c^{-2}$. Writing $w=\eta/p$ gives $M\varpi=\sqrt p\,w/(\sqrt{1+w}\,(1+2w))$, and $(1+w)(1+2w)^2-16w^2=4w(w-1)^2+w+1>0$.

(d) Parts (b) and (c) imply $P_c/P_\kappa\le\varpi^2$, and $P_\kappa\le P$ by projection. Set $a=\eta/b^2$ and $x=\sigma^2\tau^2/M^2$. Then $\sigma^2=2/(1+a)$, $\varpi=(1-a)/(1+a)$, $2\sigma\tau^2/(sM)=ax$ and $4\tau^2/s^2=a^2x$. Part (a) gives
\begin{equation}\label{eq:ratios}
 r_\kappa=\frac{(1+ax)^2}{(1+x)(1+a^2x)},\qquad
 r_c=\frac{(1-a)^2 x}{(1+x)(4+(1+a)^2x)} .
\end{equation}
Thus $1-r_\kappa=(1-a)^2 x/[(1+x)(1+a^2x)]$. For $A>0$,
\[
 \frac{x}{(1+x)(1+Ax)}\le\frac1{(1+\sqrt A)^2}
\]
since the difference of the cross products is $(1-\sqrt A\,x)^2$. Using $A=a^2$ gives $1-r_\kappa\le\varpi^2$.

(e) Write $r_c=\varpi^2 x/[(1+x)(x+\sigma^4)]$. For $x>0$ this gives the stated identity. The same inequality with $A=\sigma^{-4}$ gives $r_c\le\varpi^2/(1+\sigma^2)^2$, with equality exactly at $x=\sigma^2$, or $\tau^2=M^2$.

(f) If $x=0$, the fractions are $(r_\kappa,r_c)=(1,0)$. For $x>0$,~\eqref{eq:ratios} yields
\[
 \frac1{r_c}-\frac4{1-r_\kappa}
 =\frac{1+3a}{1-a}(1+x),\qquad
 (1+x)r_\kappa-1=\frac{ax(2-a+ax)}{1+a^2x}\ge0.
\]
Since $(1+3a)/(1-a)=1+4\eta/p>1$, we have $1/r_c>4/(1-r_\kappa)+1/r_\kappa$. Inverting proves~\eqref{eq:frontier}, strictly at every interior point with $x>0$.

The maximum follows from $\frac19-\mathcal F(\rho)=(1-3\rho)^2/[9(1+3\rho)]$.
For sharpness, take integers $k\to\infty$, $p=k^4$ and $\eta=k^3$. Then $a\to0$ and $M\sim k$. At $a=0$, $r_\kappa=1/(1+x)$ equals $u_0$ at $x_*=(1-u_0)/u_0$, with nonzero derivative in $x$. By the implicit function theorem there are $x_k\to x_*$ with $r_\kappa=u_0$ exactly. Set $\tau=M\sqrt{x_k}/\sigma$. Then $r_c\to x_*/[(1+x_*)(4+x_*)]=\mathcal F(u_0)$. Taking $\tau=0$ gives the endpoint $u_0=1$. Taking $x_k=\sqrt k$ gives $r_\kappa\to0$ and $r_c\to0$. With $W=M_0^{1/3}$ at these centers, Theorem~\ref{thm:local} gives the same limiting pairs for the two ratios of minimax regrets.
\end{proof}

\noindent The price inequalities in (d) extend to $\eta=0$ by continuity with $P_c=0$ and $\varpi=1$.

\subsection{The rule for a known strength}\label{app:strength}

Given $\kappa$, the total energy $\|X\|^2$ has known mean $d+\kappa$. Its excess $\Gamma_\kappa=\|X\|^2-d-\kappa$ predicts a part of the errors of $T$ and of $U$. With $\nu=p+2\kappa$, let $R_\kappa$ be the unit vector along $T_\kappa u+j_\kappa e$, where
\begin{equation}\label{eq:rulek}
 T_\kappa=T\Big(1-\frac{\Gamma_\kappa}{\nu}\Big),\qquad
 j_\kappa=\ind_{\{U\ge p/2\}}\,\frac{U(1-\Gamma_\kappa/\nu)-(p-2)}{r}.
\end{equation}
When $U\ge p/2$ this is the direction of $(1-\Gamma_\kappa/\nu)X-(p-2)X_\perp/U$.
Let $M\ge1$. Since $d+\kappa=b^2+\tau^2+1$,
\[
 \Gamma_\kappa=\Gamma_1+\delta^2-1,\qquad \Gamma_1=sH+2\tau\delta,\qquad 2\nu=s^2+4\tau^2 .
\]
Put $\Delta=T_\kappa-\tau=\delta-(\tau+\delta)\Gamma_\kappa/\nu$ and let $\Delta_1$ be its linear part,
\begin{equation}\label{eq:hintlin}
 \Delta_1=\delta-\frac{\tau\Gamma_1}{\nu}
 =\frac{s^2}{2\nu}\,\delta-\frac{\tau s}{\nu}\,H,\qquad
 \E\Delta_1^2=\frac{s^4/4+\tau^2s^2}{\nu^2}=\frac{s^2}{2\nu}=\frac1{\iota^2}.
\end{equation}
The second moment uses that $\delta$ and $H$ are independent and centered with unit variance. Since $2/s^2-1/\nu=4\tau^2/(s^2\nu)$,
\begin{equation}\label{eq:hintsH}
 \sigma H-\frac b\nu\,\Gamma_1
 =\frac{4b\tau^2}{s\nu}\,H-\frac{2b\tau}{\nu}\,\delta
 =-\frac{2\sigma\tau}{s}\,\Delta_1 .
\end{equation}
By~\eqref{eq:mom}, $s\le\sqrt{2\nu}$ and $|\tau|\le\sqrt{\nu/2}$, we have $\|\Gamma_\kappa\|_k\le C_k\sqrt\nu$. The two coefficients of $\Delta_1$ have squares summing to $\iota^{-2}$, and $\Delta-\Delta_1=-[\tau(\delta^2-1)+\delta\Gamma_\kappa]/\nu$. Hence
\begin{equation}\label{eq:hintD}
 \|\Delta_1\|_k\le C_k/\iota,\qquad
 \|\Delta-\Delta_1\|_k\le C_k/\sqrt\nu,\qquad
 \|\Delta\|_k\le C_k .
\end{equation}
To control the residual coordinate, let $\mathcal B=\{U<p/2\}=\{H<-s/4\}$. By~\eqref{eq:mom}, $\Prb(\mathcal B)\le C_ks^{-k}$ for every $k$. Off $\mathcal B$, equation~\eqref{eq:score} in the form $rm=\eta+(2\eta/s^2)(sH-\Delta_U)$ gives
\[
 r(j_\kappa-m)=\Big(1-\frac{2\eta}{s^2}\Big)sH+2+\frac{2\eta}{s^2}\Delta_U-\frac{U\Gamma_\kappa}{\nu}.
\]
Divide by $b$, write $U/b=b+sH/b$ and use~\eqref{eq:hintsH},
\begin{equation}\label{eq:hintres}
 \frac rb\,(j_\kappa-m)=-\frac{2\sigma\tau}{s}\,\Delta_1+\rho_1,\qquad
 \rho_1=\frac{2+(2\eta/s^2)\Delta_U}{b}-\frac b\nu(\delta^2-1)-\frac{sH\,\Gamma_\kappa}{b\nu}.
\end{equation}
Here $\|\rho_1\|_k\le C_k/b$, because $\nu\ge b^2$ and $s\sqrt\nu\le\sqrt2\,\nu$. The first term is bounded in every $L^k$ since $2|\tau|/s\le\iota$. Next $\|(b/r)\ind_{\mathcal B^c}\|_k\le C_k$. Indeed the ratio is at most $2$ on $\{U\ge b^2/4\}$ and at most $b\sqrt{2/p}$ elsewhere on $\mathcal B^c$, while $\Prb(U<b^2/4)\le\Prb(|H|>3b/8)\le C_kb^{-k}$ since $b^2/s\ge b/2$. Hence $\|(j_\kappa-m)\ind_{\mathcal B^c}\|_k\le C_k$. Off $\mathcal B$ write $j_\kappa-m=(r/b)(j_\kappa-m)-((r-b)/b)(j_\kappa-m)$. On $\mathcal B$ we have $j_\kappa=0$ and $\|m\|_k\le M+C_k\le C_kb$. Therefore
\begin{equation}\label{eq:hintrho}
 \rho_2=j_\kappa-m+\frac{2\sigma\tau}{s}\,\Delta_1,\qquad
 \|\rho_2\|_k\le C_k/b,\qquad \|j_\kappa-M\|_k\le C_k .
\end{equation}

\paragraph{The tangential error.}
Let $E_\kappa=-M\Delta+\tau(j_\kappa-m)$. By~\eqref{eq:hintrho},
\[
 E_\kappa=-\bar\Psi_\kappa\Delta_1+\rho,\qquad
 \rho=-M(\Delta-\Delta_1)+\tau\rho_2,\qquad
 \|\rho\|_k\le C_k\Big(1+\frac{|\tau|}b\Big)\le C_k\frac{\Psi_\kappa}{M}.
\]
This uses~\eqref{eq:hintD}, $M\le s/2\le\sqrt\nu$ and Lemma~\ref{lem:geo}(b). By~\eqref{eq:hintlin} and~\eqref{eq:hintD}, $\|\bar\Psi_\kappa\Delta_1\|_2=\Psi_\kappa$ and $\|\bar\Psi_\kappa\Delta_1\|_4\le C\Psi_\kappa$.
Let $\widehat q$ denote the coordinates of $R_\kappa$ and $B_\kappa=D(\widehat q-q)$. Apply~\eqref{eq:normalize} at $y=(\Delta,j_\kappa-M)$ and at $y_m=(0,m-M)$. Both have bounded moments by~\eqref{eq:mom},~\eqref{eq:hintD} and~\eqref{eq:hintrho}, and $Dt^\top(y-y_m)=E_\kappa$. Since $\Psi_\kappa\ge M$,
\[
 \Big\|B_\kappa+\frac{\bar\Psi_\kappa\Delta_1}{D}\,t\Big\|_k\le C_k\frac{\Psi_\kappa}{MD}\quad(k=2,4),\qquad
 \E\|B_\kappa\|^2=\frac{\Psi_\kappa^2}{D^2}\,\big(1+O(1/M)\big).
\]
Replacing $N/D$ by one costs at most $\|N-D\|_2\|B_\kappa\|_4^2/D\le C\Psi_\kappa^2/(MD^2)$. By~\eqref{eq:reduction},
\[
 2\sqrt\kappa D\,\reg_{R_\kappa}=\E[(N/D)\|B_\kappa\|^2]=\frac{\Psi_\kappa^2}{D^2}\,\big(1+O(1/M)\big).
\]
In particular, for $M\ge1$ we have
\begin{equation}\label{eq:pointK}
 \left|\reg_{R_\kappa}/P_\kappa-1\right|\le C/M .
\end{equation}

\subsection{Relative bounds at a known strength}\label{app:arc}

Here we compare the regret with the potentially smaller scale $P_{\kappa,0}$. Let $\mathcal A^\kappa_W$ contain all residual directions at $\kappa=\kappa_0$ and $|\tau-\tau_0|\le W/\iota_0$. With $z=(1+W)/M_0$ sufficiently small, we claim
\begin{equation}\label{eq:hintk}
 B_W(1-Cz)
 \le\frac{\mathfrak R_\kappa(\mathcal A^\kappa_W)}{P_{\kappa,0}}
 \le\frac{\sup_{\mathcal A^\kappa_W}\reg_{R_\kappa}}{P_{\kappa,0}}
 \le1+Cz .
\end{equation}
\paragraph{Upper bound on the arc.}
On $\mathcal A^\kappa_W$ we have $|\tau-\tau_0|\le W$ and
\[
 |\eta-\eta_0|=|\tau-\tau_0|\,|\tau+\tau_0|\le\frac W{\iota_0}\,(2|\tau_0|+W)\le2Ws_0,
\]
since $2|\tau_0|/\iota_0\le s_0$ and $W\le M_0\le s_0$. Thus $\mathcal A^\kappa_W\subset\mathcal U_{2W}$, and the uniform control of Appendix~\ref{app:local} applies with $2z$. Next $b\bar\Psi_\kappa=\eta+2\tau^2(1-2\eta/s^2)$, so
\[
 |b\bar\Psi_\kappa-b_0\bar\Psi_{\kappa,0}|
 \le|\eta-\eta_0|+2|\tau^2-\tau_0^2|+4\tau_0^2\Big|\frac{\eta}{s^2}-\frac{\eta_0}{s_0^2}\Big|
 \le C\Big(Wb_0+W|\tau_0|+W^2+\frac{W\tau_0^2}{s_0}\Big).
\]
The last term uses $0\le\partial_\eta(\eta/s^2)\le1/s^2$. Since $b_0\bar\Psi_{\kappa,0}\ge\max\{b_0M_0,\tau_0^2\}\ge|\tau_0|M_0$ and $s_0\ge M_0$, each of the four terms is at most $Czb_0\bar\Psi_{\kappa,0}$. Hence
\begin{equation}\label{eq:hintarc}
 b\bar\Psi_\kappa=b_0\bar\Psi_{\kappa,0}\,(1+O(z)),\qquad
 \bar\Psi_\kappa=\bar\Psi_{\kappa,0}\,(1+O(z)).
\end{equation}
Also $|\iota^2-\iota_0^2|=4|\tau^2/s^2-\tau_0^2/s_0^2|\le Cz\iota_0^2$, using $|\tau^2-\tau_0^2|\le(W/\iota_0)(2|\tau_0|+W)$, $2|\tau_0|/s_0\le\iota_0$ and $s=s_0(1+O(z))$. With $D=D_0(1+O(z))$ and $\kappa=\kappa_0$ this gives $P_\kappa=P_{\kappa,0}(1+O(z))$ on the arc. There $M\ge M_0/2\ge1$, so equation~\eqref{eq:pointK} proves the upper bound in~\eqref{eq:hintk}.

\paragraph{Lower bound on the arc.}
Parametrize the arc by $h\in[-W,W]$, $\tau=\tau_0+h/\iota_0$, $\eta=\kappa_0-\tau^2$. This path lies in $\mathcal U_{2W}$ by the inclusion proved above. Its velocity is $a(h)=(1,-2\tau/s_0)/\iota_0$. Since $|\tau^2-\tau_0^2|\le(W/\iota_0)(2|\tau_0|+W)$, $2|\tau_0|/s_0\le\iota_0$ and $W\le zs_0$, we have $\|a(h)\|^2=(1+4\tau^2/s_0^2)/\iota_0^2=1+O(z)$. The sensitivity of Appendix~\ref{app:path} is
\[
 \varphi(h)=-\frac{\eta+2\tau^2(1-2\eta \mathcal I_U(\eta))}{b_0\iota_0}
 =-\frac{b\bar\Psi_\kappa-4\tau^2\eta\,(\mathcal I_U(\eta)-s^{-2})}{b_0\iota_0}.
\]
On the arc $M\ge1$, so $\eta=Mb\ge1$. By~\eqref{eq:info} the last term of the numerator lies between $0$ and $4\tau^2(2\eta+1)/s^4\le4b\bar\Psi_\kappa/s^2$, because $\tau^2\le b\bar\Psi_\kappa$. With~\eqref{eq:hintarc} and $\Psi_{\kappa,0}=\bar\Psi_{\kappa,0}/\iota_0$, this gives $|\varphi(h)|=\Psi_{\kappa,0}(1+O(z))$ at every $h$. Lemma~\ref{lem:path} with $\Psi_*=\Psi_{\kappa,0}(1-Cz)$ yields
\[
 \inf_{\widehat u}\sup_{\mathcal A^\kappa_W}\reg_{\widehat u}
 \ge\frac{\Psi_{\kappa,0}^2}{2\sqrt{\kappa_0}\,D_0^3}\,\frac{W^2}{W^2+\pi^2}(1-C'z)
 =P_{\kappa,0}\,\frac{W^2}{W^2+\pi^2}(1-C'z).
\]
This completes~\eqref{eq:hintk}.

\subsection{The rule for a known angle}\label{app:angle}

We start with an absolute error bound, which also covers angles close to $90^\circ$ where $P_c$ can be arbitrarily small.
For $0<|c|<1$, recall $\zeta=(1-c^2)/c^2$ and $\eta=\zeta\tau^2$. The projection $T$ and the residual energy $U-p$ give two estimates of $\tau$. The rule $R_c$ returns the direction of $\widehat\tau u+\widehat\jmath e$, where
\begin{equation}\label{eq:rulec}
\begin{gathered}
 \widetilde\eta=(U-p)_+,\qquad
 \widetilde\tau=\operatorname{sign}(c)\sqrt{\widetilde\eta/\zeta},\qquad
 \omega=\frac{2\zeta\widetilde\eta}{p+2\widetilde\eta},\\
 \widehat\tau=\frac{T+\omega\widetilde\tau}{1+\omega},\qquad
 \widehat\eta=\zeta\widehat\tau^2,\qquad
 \widehat\jmath=\ind_{\{U\ge p/2\}}\frac{\widehat\eta(U+\widehat\eta)}{(p+2\widehat\eta)r}.
\end{gathered}
\end{equation}
At $c=0$ return $e$, and at $|c|=1$ return $cu$. These choices agree with Proposition~\ref{prop:oracle} and give zero regret. The rule is not continuous at $c=0$. As $c\to0$ the regret of the interior rule does not vanish, because on $\{U<p/2\}$ it returns $\pm u$. The term $C_KM^{-K}$ in Lemma~\ref{lem:angle} covers this event. For the proof at interior angles we may reverse $u$ and assume $\tau>0$. The precision of the linear approximation to $\widetilde\tau$ and the sum of the two precisions are
\[
 \omega_0=\frac{4\zeta\eta}{s^2}=\frac{\sigma^2 M^2}{\tau^2},\qquad
 1+\omega_0=\iota_c^2 .
\]
In particular $\tau\iota_c\ge M$ even when $\tau$ is small.

\begin{lemma}[Error at a known angle]\phantomsection\label{lem:angle}
For $M\ge1$, $0<|c|<1$ and $K\ge1$,
\begin{equation}\label{eq:angleabsolute}
 \left|\sqrt{2\sqrt\kappa D^3\,\reg_{R_c}(\mu)}-\Psi_c\right|
 \le
 \begin{cases}
 C/\iota_c+C_K M^{-K},&|\tau|\le M,\\
 C(1+|\tau|/b),&|\tau|\ge M .
 \end{cases}
\end{equation}
Here $C$ is absolute and $C_K$ depends only on $K$.
\end{lemma}
\begin{proof}
We start with the projection error. Write $\Delta=\widehat\tau-\tau$ and let $\Delta_1$ be its linear part. Independence and unit variance of $\delta$ and $H$ give
\[
 \Delta_1=\frac{\delta+\sqrt{\omega_0}H}{1+\omega_0},
 \qquad \E\Delta_1^2=\iota_c^{-2},\qquad \|\Delta_1\|_k\le C_k/\iota_c .
\]
We use~\eqref{eq:mom} for any fixed moment order $k$. On the event $\mathcal G=\{|H|\le M/4\}$, we have $\eta/2\le\widetilde\eta=\eta+sH\le3\eta/2$ since $sM\le2\eta$. Thus $U$ is between $b^2/2$ and $3b^2/2$. Also $\Prb(\mathcal G^c)\le C_k M^{-k}$.
Put $\widetilde\Delta=\widetilde\tau-\tau$. Everywhere,
\[
 |\widetilde\Delta|\le\frac{s|H|}{\zeta(\widetilde\tau+\tau)}
 \le\frac{2|H|}{\sqrt{\omega_0}},\qquad
 \omega\le\omega_0(1+2|H|/M).
\]
The second bound follows because $x/(p+2x)$ grows at most proportionally with $x$. Thus $|\Delta|\le|\delta|+\min(1,\omega)|\widetilde\Delta|\le|\delta|+2|H|\sqrt{1+2|H|}$ by $\min(1,\omega)\le\sqrt\omega$ and $M\ge1$, so $\|\Delta\|_k\le C_k$.

On $\mathcal G$, $\widetilde\Delta=H/\sqrt{\omega_0}-\widetilde\Delta^2/(2\tau)$ and $|\omega-\omega_0|\le2\omega_0|H|/M\le\omega_0/2$. Subtracting the linear part gives
\[
 (1+\omega)(\Delta-\Delta_1)
 =(\omega-\omega_0)(\widetilde\Delta-\Delta_1)-\frac{\omega_0 \widetilde\Delta^2}{2\tau}.
\]
The right side on $\mathcal G$ has $L^k$ norm at most
$C_k(\sqrt{\omega_0}/M+\omega_0/(M\iota_c)+1/\tau)\le C_k\iota_c/M$.
Since $1+\omega\ge\iota_c^2/2$ there,
\begin{equation}\label{eq:angleproj}
 \|(\Delta-\Delta_1)\ind_{\mathcal G}\|_k\le\frac{C_k}{M\iota_c},
 \qquad \|\Delta\ind_{\mathcal G}\|_k\le\frac{C_k}{\iota_c}.
\end{equation}
To bound the residual error, fix $U$ and let $\phi(x)=x(U+x)/(p+2x)$. The score identity~\eqref{eq:score} gives $rm=\phi(\eta)-(2\eta/s^2)\Delta_U$. This suggests the plug-in coordinate in~\eqref{eq:rulec}. On $\mathcal B^c=\{U\ge p/2\}$, direct subtraction gives
\begin{equation}\label{eq:anglephi}
\begin{aligned}
 r(\widehat\jmath-m)&=(\widehat\eta-\eta)\Phi(\widehat\eta)+(2\eta/s^2)\Delta_U,\\
 \Phi(x)&=\frac{Up+p(x+\eta)+2x\eta}{(p+2x)(p+2\eta)}\\
 &=\frac{\sigma^2}{2}+\frac{2\varpi H}{s}
   -\frac{p(2U-p)(x-\eta)}{(p+2x)(p+2\eta)^2}.
\end{aligned}
\end{equation}
On $\mathcal G\subset\mathcal B^c$, use $\widehat\eta-\eta=\zeta\Delta(2\tau+\Delta)$, $\tau\iota_c\ge M\ge1$ and~\eqref{eq:angleproj} to obtain
\[
 \|(\widehat\eta-\eta)\ind_{\mathcal G}\|_k
 \le C_k\zeta\tau/\iota_c=C_k bM/(\tau\iota_c)\le C_k b .
\]
Since $0\le2U-p\le s^2$ there,~\eqref{eq:anglephi} yields
$\|(\Phi(\widehat\eta)-\sigma^2/2)\ind_{\mathcal G}\|_k\le C_k/b$.
In particular $\|(\widehat\jmath-m)\ind_{\mathcal G}\|_k\le C_k$. Keeping the linear term gives
\[
 \frac rb\,\tau(\widehat\jmath-m)=\sigma^2 M\Delta+Y,\qquad
 \|Y\ind_{\mathcal G}\|_k\le C_k\left(
 \frac{M}{\tau\iota_c^2}+\frac{M}{b\iota_c}+\frac{\tau}{b}\right)
 \le\frac{C_k(1+\tau/b)}{\iota_c}.
\]
The three terms come respectively from $\zeta\Delta^2$, the fluctuation of $\Phi$, and $\Delta_U$. The last inequality uses $\tau\iota_c\le\tau+\sqrt2 M$. Replacing $r/b$ by one on the left preserves this error bound by H\"older's inequality, $b/r\le\sqrt2$ and~\eqref{eq:mom}.

\paragraph{The part of the error that rotates the decision.}
Let $w_\beta=(\Delta,\widehat\jmath-m)$ and $E_\beta=(J\beta)^\top w_\beta$. Since $\sigma^2-1=\varpi$, the two coordinates combine as
\begin{equation}\label{eq:angletangent}
\begin{aligned}
 E_\beta&=-m\Delta+\tau(\widehat\jmath-m)=M\varpi\Delta_1+\rho,\\
 \|\rho\ind_{\mathcal G}\|_k&\le C_k(1+\tau/b)/\iota_c,\qquad
 \|w_\beta\ind_{\mathcal G}\|_k\le C_k .
\end{aligned}
\end{equation}
Indeed the additional errors are $M\varpi(\Delta-\Delta_1)$ and $-(m-M)\Delta$, controlled by~\eqref{eq:angleproj} and~\eqref{eq:mom}. The leading term has $L^2$ norm $\Psi_c$.

\paragraph{Normalization at the observed informed estimate.}
When $\Psi_c$ is small, we need a normalization error proportional to the tangential error. Write $\widehat N=\|\beta+w_\beta\|$, $a=q^\top(\beta+w_\beta)$ and $L=N(1-q^\top\widehat q)$ for the coordinates $\widehat q$ of $R_c$. Since $\widehat N^2-a^2=E_\beta^2/N^2$, for $a>0$ we have the exact identity
\begin{equation}\label{eq:angleidentity}
 L=\frac{E_\beta^2}{N\widehat N(\widehat N+a)} .
\end{equation}
Put $\Lambda=\sqrt{2D^3 L}$. By~\eqref{eq:reduction}, $\|\Lambda\|_2^2=2\sqrt\kappa D^3\reg_{R_c}$.
On $\mathcal E=\mathcal G\cap\{|m-M|+\|w_\beta\|\le M/2\}$, each of $N,\widehat N,a$ differs from $D$ by at most $|m-M|+\|w_\beta\|\le D/2$. Thus
\[
 \big|\Lambda-|E_\beta|\big|
 \le C|E_\beta|\,\frac{|m-M|+\|w_\beta\|}{D}.
\]
By~\eqref{eq:angletangent} and H\"older's inequality the $L^2$ norm on $\mathcal E$ of the right side is at most $C(M\varpi+1+\tau/b)/(D\iota_c)$. Also $\Prb(\mathcal E^c)\le C_k M^{-k}$ and $\|M\varpi\Delta_1\ind_{\mathcal E^c}\|_2\le C/\iota_c$ by the fourth moment bound. Comparing $\Lambda$ to $M\varpi|\Delta_1|$ yields
\[
 \big|\|\Lambda\|_2-\Psi_c\big|
 \le C(1+\tau/b)/\iota_c+\|\Lambda\ind_{\mathcal E^c}\|_2 .
\]

\paragraph{The exceptional event.}
If $\tau\le M$, then $D\le\sqrt2 M$ and $L\le2N\le2(D+|m-M|)$. Hence
$\|\Lambda\ind_{\mathcal E^c}\|_2^2\le C_k M^{4-k/2}$ by Cauchy--Schwarz. Taking $k=4K+8$ proves the first line of~\eqref{eq:angleabsolute}.

If $\tau\ge M$, $D$ can be much larger than $M$. The first formula for $\Phi$ in~\eqref{eq:anglephi} gives $0\le\Phi(x)\le 1+2U/s^2\le3+|H|$ for all $x\ge0$, since $2/s\le1$. On $\mathcal B^c$ it follows that
\[
 |\widehat\jmath-m|\le\frac br
 \left[\left(\frac{2M}{\tau}|\Delta|+\frac M{\tau^2}\Delta^2\right)(3+|H|)
       +\frac{2M}{s^2}|\Delta_U|\right].
\]
The moment bound on $(b/r)\ind_{\mathcal B^c}$ from the proof of~\eqref{eq:hintrho}, together with $\|\Delta\|_k\le C_k$, gives
\[
 \|w_\beta\ind_{\mathcal B^c}\|_k\le C_k,\qquad
 \|E_\beta\ind_{\mathcal B^c}\|_k\le C_k(M+\tau/b).
\]
Here $N\ge\tau$ and $D\le\sqrt2\tau$. We bound $\E[\Lambda^2\ind_{\mathcal E^c}]$ on three regions.
\begin{itemize}
\item On $\mathcal E^c\cap\mathcal B^c$ with $\|w_\beta\|\le\tau/2$, $a\ge N/2$, so~\eqref{eq:angleidentity} gives $\Lambda^2\le C E_\beta^2$. The contribution is at most $C(M+\tau/b)^2\Prb(\mathcal E^c)^{1/2}\le C(1+\tau/b)^2$.
\item On $\mathcal B^c$ with $\|w_\beta\|>\tau/2$, use $L\le2\|w_\beta\|^2/N$ from Appendix~\ref{app:norm}. Then $\Lambda^2\le C\tau^2\|w_\beta\|^2\le C'\|w_\beta\|^4$. The fourth moment bound suffices here.
\item On $\mathcal B$ we have $\widehat\jmath=0$ and $m^2\le\eta\le b^2$. Applying the bound on $L$ gives $\Lambda^2\le C\tau^2(\Delta^2+b^2)$. Since $\Prb(\mathcal B)\le C_k s^{-k}$, the contribution is at most $C\tau^2 b^2/s^4\le C(\tau/b)^2$.
\end{itemize}
This proves the second line of~\eqref{eq:angleabsolute}.
\end{proof}

\paragraph{Relative accuracy.}
Define $\vartheta_c=\Psi_c/(1+|\tau|/b)$. With $K=1$ both errors in~\eqref{eq:angleabsolute} are at most $C(1+|\tau|/b)$, since $\iota_c\ge1$ and $M\ge1$. Dividing by $\Psi_c$ gives, for $M\ge1$ and $0<|c|<1$,
\begin{equation}\label{eq:anglepoint}
 \left|\sqrt{\reg_{R_c}/P_c}-1\right|\le C/\vartheta_c
\end{equation}
with an absolute constant. If $\vartheta_c\ge1$, then $M\ge\Psi_c\ge1$ by Lemma~\ref{lem:geo}(c), so~\eqref{eq:anglepoint} applies. With $x=\sqrt{\reg_{R_c}/P_c}$ it gives $|x^2-1|\le|x-1|(2+|x-1|)\le C(2+C)/\vartheta_c$.
A finer form is useful for angles tending to orthogonality. For $M\ge1$ and $|\tau|\ge M^{-K}$,
\begin{equation}\label{eq:anglerel}
 \left|\sqrt{\reg_{R_c}/P_c}-1\right|
 \le C_K\,\frac{1+|\tau|/b}{M\varpi}.
\end{equation}
Indeed $\iota_c\le\sqrt3$ if $|\tau|\ge M$. Otherwise use the first line of~\eqref{eq:angleabsolute} with $K+1$ and $\iota_c\le1+\sqrt2 M^{K+1}$.

The absolute bound also compares $R_c$ with the price $P$ of knowing neither number. For $M\ge1$ and $0<|c|<1$,
\begin{equation}\label{eq:angleninth}
 \sqrt{\frac{\reg_{R_c}(\mu)}{P(\mu)}}
 \le\frac{\varpi}{2+\varpi}+\frac CM\le\frac13+\frac CM
\end{equation}
with an absolute constant. This follows from~\eqref{eq:amplitude} with $I=c$ and Lemma~\ref{lem:geo}(e). At $c=0$ and $|c|=1$ the rule has zero regret.

\subsection{Relative bounds at a known angle}\label{app:ray}

For $0<|c_0|<1$, let $\mathcal A^c_W$ contain all residual directions at $c=c_0$ and $|\tau-\tau_0|\le W/\iota_{c,0}$. We use $z=(1+W)/M_0$ as before. For $W>0$ and $M_0\ge C_*(1+W)$, the ray satisfies
\begin{equation}\label{eq:raybound}
 \inf_{\widehat u}\sup_{\mu\in\mathcal A^c_W}\reg_{\widehat u}(\mu)
 \ge P_{c,0}\,\frac{W^2}{W^2+\pi^2}(1-Cz)(1-1/p)^2 .
\end{equation}
Take $c>0$ by symmetry. Write $\tau=\tau_0+h/\iota_{c,0}$, $\eta=\zeta\tau^2$ for $|h|\le W$. Since $\tau_0\iota_{c,0}\ge M_0$,
\begin{equation}\label{eq:raywidth}
 |\tau/\tau_0-1|\le W/M_0,\qquad
 |\eta-\eta_0|\le Ws_0+\frac{s_0^2 W^2}{4\eta_0}\le2Ws_0 .
\end{equation}
The second inequality uses $2\zeta\tau_0/s_0\le\iota_{c,0}$ and $\zeta/\iota_{c,0}^2\le s_0^2/(4\eta_0)$. The last step uses $W\le M_0\le2\eta_0/s_0$. In particular $\tau$ stays positive, $\sqrt{\kappa/\kappa_0}=\tau/\tau_0$ and the path lies in $\mathcal U_{2W}$. The quantities $b,s,M,D,\varpi$ change by relative $O(z)$ along it, as does $\iota_c$ by $\iota_c^2=1+4\zeta\eta/s^2$. Consequently
\begin{equation}\label{eq:rayprices}
 \Psi_c=\Psi_{c,0}(1+O(z)),\qquad P_c=P_{c,0}(1+O(z)).
\end{equation}
The path has velocity $a(h)=(1,2\zeta\tau/s_0)/\iota_{c,0}$. By~\eqref{eq:raywidth},
\[
 \|a(h)\|^2=\frac{1+4\zeta^2\tau^2/s_0^2}{\iota_{c,0}^2}=1+O(z).
\]
Since $\zeta\tau^2=\eta$, the sensitivity of Appendix~\ref{app:path} is
\[
 \varphi(h)=\frac{-\eta+2\eta(1-2\eta \mathcal I_U(\eta))}{b_0\iota_{c,0}}
 =\frac{\eta\varpi(1-\theta)}{b_0\iota_{c,0}},\qquad
 0\le\theta\le\frac{8\eta+4}{s^4\varpi}\le\frac1p .
\]
The bound on $\theta$ follows from~\eqref{eq:info}, $\varpi=2p/s^2$ and $8\eta+4\le2s^2$. Since $\eta\varpi/b_0=M_0\varpi_0(1+O(z))$, we have $\varphi(h)\ge\Psi_{c,0}(1-Cz)(1-1/p)$ at every $h$. Lemma~\ref{lem:path} now yields~\eqref{eq:raybound}.

For $z_c=(1+W)/\vartheta_{c,0}$ sufficiently small, the relative bounds along the ray are
\[
 B_W(1-Cz_c)
 \le \frac{\mathfrak R_c(\mathcal A^c_W)}{P_{c,0}}
 \le \frac{\sup_{\mathcal A^c_W}\reg_{R_c}}{P_{c,0}}
 \le 1+Cz_c .
\]
Since $\vartheta_{c,0}\le\Psi_{c,0}\le M_0$ and $\Psi_{c,0}<\sqrt p/4$ by Lemma~\ref{lem:geo}, both $z$ and $1/p$ are at most $z_c$. Thus~\eqref{eq:raybound} gives the lower bound. Along the segment $\tau$, $b$ and $\Psi_c$ change by relative $O(z)$, by~\eqref{eq:raywidth} and~\eqref{eq:rayprices}. So $\vartheta_c\ge\vartheta_{c,0}/2$ throughout, and~\eqref{eq:anglepoint} with the comparison of prices gives the upper bound.
More generally, for fixed $K\ge1$ and $|\tau_0|\ge M_0^{-K}$, the same two-sided conclusion holds with
\[
 z'=\frac{(1+W)(1+|\tau_0|/b_0)}{M_0\varpi_0}
\]
in place of $z_c$ whenever $z'$ is sufficiently small depending only on $K$. Here $z'\le z_c$, which helps near orthogonality. Indeed $z\le z'$ and $1/p\le z'$ since $M_0\varpi_0<\sqrt p/4$. Along the segment, $|\tau|\ge|\tau_0|/2$ and $M\ge M_0/2$, hence $|\tau|\ge M^{-K-1}$ for $M_0\ge2^{K+2}$. Apply~\eqref{eq:anglerel} with $K+1$ and use~\eqref{eq:rayprices}.

\subsection{Prices at a fixed angle}\label{app:fixed}

For fixed $0<|c|<1$ and $\sqrt p\ll\kappa\ll p$, the three local prices satisfy
\[
 P\sim\frac1{|c|\kappa},\qquad
 P_\kappa\sim\frac{(1+c^2)^2}{2|c|^3p},\qquad
 P_c\sim\frac{(1-c^2)^2}{2|c|^3p}.
\]
Here $\eta=(1-c^2)\kappa=o(p)$, so $b^2\sim p$, $s^2\sim2p$, $\sigma^2\to2$, $\varpi\to1$ and $M\sim(1-c^2)\kappa/\sqrt p\to\infty$. Also $M^2/\tau^2\to0$, so $D\sim|c|\sqrt\kappa$ and $P\sim1/(|c|\kappa)$. Next $2\sigma\tau^2/s\sim2c^2\kappa/\sqrt p$ and $\iota\to1$, so $\Psi_\kappa\sim(1+c^2)\kappa/\sqrt p$. Finally $\iota_c\to1$ and $\Psi_c\sim(1-c^2)\kappa/\sqrt p$. Dividing $\Psi_\kappa^2$ and $\Psi_c^2$ by $2\sqrt\kappa D^3\sim2|c|^3\kappa^2$ gives the three equivalents above. Their relative errors are $O(\kappa/(c^2p))$ with an absolute constant when $\kappa\le c^2p$. Indeed every approximation above has relative error $O(\eta/p)$, $O(\tau^2/p)$ or $O(M^2/\tau^2)$, and $M^2/\tau^2\le\kappa/(c^2p)$. Here $\vartheta_c\sim M\to\infty$. The pointwise estimates~\eqref{eq:pointR}, \eqref{eq:pointK} and~\eqref{eq:anglepoint} show that the three regrets are asymptotic to the stated prices.

The same equivalents hold for $\mathfrak R_I(\mathcal U_W)$ when $1\ll W\ll M_0$ at centers with $c_0=c$. Indeed $W\ll M_0\ll|\tau_0|$ and $Ws_0\ll\eta_0$, so $\kappa/\kappa_0\to1$ and the cosine tends to $c_0$ uniformly on the square. The preceding estimates are uniform for cosines in a compact subset of $0<|c|<1$. This proves the upper bounds. For the lower bounds, use Theorem~\ref{thm:local} with neither number. With one number given, the square contains $\mathcal A^\kappa_{W/2}$ and $\mathcal A^c_{W/2}$ by the inclusions proved after~\eqref{eq:hintk} and in~\eqref{eq:raywidth}. Apply~\eqref{eq:hintk} and~\eqref{eq:raybound} at width $W/2$. Their lower factors tend to one.

\section{Three information levels on the same set of targets}\label{app:worst}

We prove Theorem~\ref{cor:const} in three steps. First we locate the maxima of the local prices. Next we bound the actual regret of each rule, including where a local approximation would be inaccurate. Finally we place the three least favorable neighborhoods just above a common minimal strength.

\subsection{The three profiles near orthogonality}\label{app:profiles}

First fix the actual strength $\kappa$ and assume $\kappa\le p/8$. We allow this wider range for the upper bound because the actual strength can exceed the minimal one. Put
\[
 \epsilon=\frac{\kappa}{p+\kappa},\qquad x=c^2=\epsilon y,\qquad
 a=\frac M{M_\kappa}=\frac{1-x}{\sqrt{1-\epsilon x}} .
\]
Then $1-x\le a\le1$, $\tau^2=M_\kappa^2 y$ and $D^2=M_\kappa^2(y+a^2)$. The formulas in~\eqref{eq:price} and Appendix~\ref{app:hint} give
\begin{equation}\label{eq:scaledprices}
 \frac{(P,P_\kappa,P_c)}{G_\kappa}
 =\frac1{2(y+a^2)^{3/2}}
 \left(a^2+\sigma^2y,\ \frac{\Psi_\kappa^2}{M_\kappa^2},\
       \frac{a^2\varpi^2 y}{y+\sigma^2 a^2}\right).
\end{equation}
We extend $P_c$ to zero at $c=0$ and $|c|=1$. The formulas for the other prices at $|c|=1$ refer to their continuous extensions.
For $0\le y\le\min\{L,1/\epsilon\}$ with $L$ fixed we have $a=1+O_L(\epsilon)$, $\varpi=1+O(\epsilon)$ and $\sigma^2=2+O(\epsilon)$. Also
\[
 \frac{\Psi_\kappa}{M_\kappa}=
 \frac{a+2\sigma M_\kappa y/s}{\sqrt{1+4M_\kappa^2 y/s^2}}
 =1+O_L(\epsilon),
\]
since $M_\kappa/s\le\kappa/(\sqrt2 p)$ and $\epsilon\le1/9$. The denominators in~\eqref{eq:scaledprices} stay bounded away from zero since $y+a^2\ge y+(1-\epsilon y)^2\ge1$. Thus~\eqref{eq:profiles} approximates the three prices in units of $G_\kappa$ with uniform additive error $O_L(\epsilon)$.

The derivatives of the first and third profiles have the signs of $1-2y$ and $4-2y-3y^2$, respectively. The second decreases. Their maxima are exactly the three constants $A_I$ in Theorem~\ref{cor:const}. To exclude more distant angles, Lemma~\ref{lem:geo} and~\eqref{eq:scaledprices} give
\[
 0\le P_c,P_\kappa\le P\le G_\kappa/\sqrt{y+a^2}.
\]
For $y>400$ this is below even the smallest of the three maxima in units of $G_\kappa$. Taking $L=400$ shows that the three suprema of the scaled prices equal their respective $A_I+O(\epsilon)$. Evaluating at the centers in the table gives the matching lower estimates.

\paragraph{How much does the model add to the panel?}
Take $\sqrt p\ll\kappa\ll p$ and fix $y\ge0$. In units of $\sqrt\epsilon=M_\kappa/\sqrt\kappa$, the source line with the correct sign has cosine $\sqrt y$. Equation~\eqref{eq:first} applied to the full observation in dimension $d$ with noncentrality $\kappa$ gives
\[
 \frac{\sqrt\kappa}{\sqrt{d+\kappa+1}}
 \le \E_\mu\!\left[\frac{X^\top u_\star}{\|X\|}\right]\le
 \frac{\sqrt\kappa}{\sqrt d}.
\]
Indeed, given $\|X\|$, the conditional mean of $X^\top\mu/\|X\|$ is $\sqrt\kappa A_d(\sqrt\kappa\|X\|)$ by the spherical calculation in Appendix~\ref{app:moments}. Both bounds are asymptotic to $\sqrt\epsilon\sim\sqrt{\rho_{\mathrm{panel}}}$, as claimed in Section~\ref{sec:near}. By~\eqref{eq:size},
$\bar V/\sqrt\epsilon=\sqrt{y+a^2}\to\sqrt{1+y}$.
The approximation error $|V-\bar V|$ and the regret of $R$ are $O(G_\kappa)$ by Appendix~\ref{app:moments} and~\eqref{eq:point}. Since $G_\kappa/\sqrt\epsilon=M_\kappa^{-2}$,
\[
 \frac{V}{\sqrt\epsilon},\
 \frac{\E_\mu[R^\top u_\star]}{\sqrt\epsilon}\longrightarrow\sqrt{1+y},
 \qquad \frac{G_\kappa}{V}\sim\frac{1}{M_\kappa^2\sqrt{1+y}} .
\]
Thus $R$ multiplies the panel's expected correlation by a factor tending to $\sqrt{1+y}$. By~\eqref{eq:pointR} and~\eqref{eq:profiles}, the fraction of the informed learner's expected correlation lost to adaptation is
\[
 \frac{\reg_R}{V}\sim\frac{1+2y}{2(1+y)^2 M_\kappa^2}.
\]
At $y=1$ and $c>0$, the model's correlation matches the panel's expected correlation to first order. Combining the two with $R$ gives a relative gain over the panel tending to $\sqrt2-1\approx41\%$, even as both correlations tend to zero.

\subsection{Bounds away from orthogonality}

For $|c|\ge1/2$ we need only $O(1/\kappa)$ regret since $1/\kappa=\sqrt\epsilon\,G_\kappa$. Equation~\eqref{eq:point} gives this directly for $R$. The next two bounds cover the other rules even when the residual is weak.

\begin{lemma}[Known strength away from orthogonality]\label{lem:crude}
There is an absolute constant $C$ such that $\reg_{R_\kappa}(\mu)\le C/(|c|\kappa)$ for $d\ge4$ and every $\mu$ with $c\ne0$.
\end{lemma}
\begin{proof}
Let $\widehat\beta=(T_\kappa,j_\kappa)$. As in Appendix~\ref{app:norm}, matching lengths gives $2NL=\|\beta-N\widehat q\|^2\le4\|\widehat\beta-\beta\|^2$ for $L=N(1-q^\top\widehat q)$, and $N\ge|\tau|$. So $\sqrt\kappa\,\reg_{R_\kappa}=\E L\le2\E\|\widehat\beta-\beta\|^2/|\tau|$, and it suffices to bound $\E\|\widehat\beta-\beta\|^2$ by an absolute constant. The fourth central moments of $U$ and $T^2$ are $3s^4+48(p+4\eta)$ and $3(2+4\tau^2)^2+48(1+4\tau^2)$. Hence $\E(U-b^2)^4\le Cs^4$, $\E\Gamma_\kappa^4\le C\nu^2$, $\E T^4\le C(1+\tau^2)^2$ and $\E U^2\le Cb^4$. Since $1+\tau^2\le\nu$, $\E(T_\kappa-\tau)^2\le2+2(\E T^4\,\E\Gamma_\kappa^4)^{1/2}/\nu^2\le C$. Off $\mathcal B$, $j_\kappa-m=(r-(p-2)/r-m)-r\Gamma_\kappa/\nu$. Lemma~\ref{lem:stein} with $h=p-2$, the bound $\gamma\le1/(p-2)$ and the conditioning step of its proof give $\E(r-(p-2)/r-m)^2\le2$, and $\E[U\Gamma_\kappa^2]/\nu^2\le(\E U^2\,\E\Gamma_\kappa^4)^{1/2}/\nu^2\le C$. On $\mathcal B$, $j_\kappa=0$ and $m^2\le\eta$, while $\Prb(\mathcal B)\le\E(U-b^2)^4/(s^2/4)^4\le C/s^4$.
\end{proof}

\begin{lemma}[Known angle, weak residual]\label{lem:weak}
For $d\ge4$, $|c|\ge1/2$ and $M<1$, $\reg_{R_c}\le C/\kappa$ with an absolute constant.
\end{lemma}
\begin{proof}
The case $|c|=1$ is immediate. Take $c>0$ by symmetry and $\kappa\ge1$ since regret is at most two. Then $\tau\ge1/2$ and $\zeta\le3$. Also $\eta^2<p+\eta$, so $\eta\le2\sqrt p$ and $s^2\le7p$. As in Lemma~\ref{lem:crude}, it suffices to bound $\E[\Delta^2+(\widehat\jmath-m)^2]$.
The moment argument for $H$ in~\eqref{eq:mom} holds for every $\eta$. Even for small $\eta$, $(2\eta/s^2)\Delta_U$ has bounded moments since
\[
 (2\eta/s^2)\Delta_U=(2\eta/s^2)\E[Z_1^2-1\mid U]-(2\ell/s^2)\E[Z_1\mid U]
\]
and both coefficients are bounded. For the projection error, use $\widetilde\eta\le\eta+s|H|$ and $\widetilde\eta/(\widetilde\tau+\tau)\le\sqrt{\zeta\widetilde\eta}$. Then
\[
 |\Delta|\le|T-\tau|+\omega|\widetilde\tau-\tau|
 \le|T-\tau|+\frac{2\sqrt\zeta\,(\sqrt\eta+\sqrt{s|H|})s|H|}{p}
 \le|T-\tau|+C(|H|+|H|^{3/2}).
\]
On $\mathcal B^c=\{U\ge p/2\}$, the quantities $1/r,\zeta/r,\zeta\tau/r=\eta/(\tau r)$ are bounded. Equation~\eqref{eq:anglephi}, $\Phi\le3+|H|$ and $\widehat\eta-\eta=\zeta\Delta(2\tau+\Delta)$ now give a bounded second moment for $\widehat\jmath-m$ on this event. On $\mathcal B$ the squared error is $m^2\le\eta\le2\sqrt p$ and $\Prb(\mathcal B)\le C/s^4$.
\end{proof}

\subsection{From prices to regret on a sphere}

As in Appendix~\ref{app:profiles}, suppose $\kappa\le p/8$ and take $M_\kappa$ sufficiently large. For $|c|\le1/2$ we have $M\ge3M_\kappa/4$. By~\eqref{eq:amplitude}, $\sqrt{\reg_{R_I}/P}=\lambda_I+O(1/M)$ for each rule. Squaring and using $\lambda_I=\sqrt{P_I/P}\le1$ and $P\le G_\kappa$ gives
\begin{equation}\label{eq:priceerror}
 \max_I|\reg_{R_I}-P_I|\le C G_\kappa/M_\kappa
 \qquad (|c|\le1/2).
\end{equation}
For $|c|\ge1/2$, equation~\eqref{eq:point} and Lemmas~\ref{lem:crude} and~\ref{lem:weak} leave only $R_c$ with $M\ge1$. In this case~\eqref{eq:amplitude} gives $\reg_{R_c}\le C P\le C/(\sqrt\kappa D)\le2C/\kappa$, since $D\ge|\tau|\ge\sqrt\kappa/2$.

All three centers have $|c|\le1/2$. By~\eqref{eq:priceerror} and Appendix~\ref{app:profiles}, the largest regret over $|c|\le1/2$ in units of $G_\kappa$ equals $A_I+O(\epsilon+M_\kappa^{-1})$ for each rule. Outside this region the scaled regret is at most $C\sqrt\epsilon$. Since $A_I>0$, the inequality
$C\sqrt\epsilon\le A_I+C^2\epsilon/(4A_I)$
absorbs this outer bound into the same estimate. Thus
\[
 \sup_{\|\mu\|^2=\kappa}\reg_{R_I}(\mu)/G_\kappa=A_I+O(\epsilon+M_\kappa^{-1}).
\]
In particular the known-angle regret divided by $G_\kappa$ vanishes both for $y\to0$ and for $y\to\infty$ in the stated asymptotic regime, by~\eqref{eq:scaledprices} and~\eqref{eq:priceerror}.

\subsection{A common set of strengths for the upper and lower bounds}\label{app:band}

Here $\kappa$ is the minimal strength, $\kappa'=\|\mu\|^2$ the actual strength, and $K=M_\kappa$. For $0<\delta\le1/2$ let $[\kappa,(1+\delta)\kappa]\subseteq\mathcal S\subseteq[\kappa,\infty)$. Define $\mathcal T=\{\mu:\|\mu\|^2\in\mathcal S\}$ and write $\mathfrak R_I=\mathfrak R_I(\mathcal T)$ as in Section~\ref{sec:hint}. All learners may know $\mathcal S$. Theorem~\ref{cor:const} takes $\mathcal S=[\kappa,\infty)$.
We prove the following quantitative version of Theorem~\ref{cor:const}. For $\kappa\le p/16$ and $K$ sufficiently large,
\begin{equation}\label{eq:banderror}
 \left|\frac{\mathfrak R_I}{A_I G_\kappa}-1\right|
 \le C\left(\frac{\kappa}{p}+\frac{1}{K^{2/3}}+\frac{1}{(\delta K)^2}\right)
\end{equation}
with an absolute constant $C$. The same estimate holds for the worst regret of each listed rule. For $\mathcal S=[\kappa,\infty)$ take $\delta=1/2$, and the last term is at most $4K^{-2/3}$. The upper bound uses only that no strength is below $\kappa$. The lower bound uses only strengths within $\delta\kappa$ of $\kappa$. Thus for $\sqrt p\ll\kappa\ll p$, all three limits persist on intervals of width $\delta\kappa\gg\sqrt{p+\kappa}$ starting at $\kappa$, since $\delta K=\delta\kappa/\sqrt{p+\kappa}$.

\paragraph{An upper bound over all stronger signals.}
The same three rules work on every sphere, so it suffices to bound their worst regret on each sphere of strength $\kappa'\ge\kappa$. The weakest sphere dominates.
First let $\kappa'\le p/8$ and $\rho=\kappa'/\kappa\ge1$. Then $M_{\kappa'}\ge K$, and the preceding subsection bounds the worst regret on this sphere by $G_{\kappa'}(A_I+C(\rho\kappa/p+K^{-1}))$. Here $\rho\kappa/p\le1/8$ and
\[
 \frac{G_{\kappa'}}{G_\kappa}=\rho^{-3/2}\sqrt{\frac{p+\kappa'}{p+\kappa}}
 \le\rho^{-3/2}\Big(1+\frac{\rho\kappa}{2p}\Big).
\]
In units of $G_\kappa$ the worst regret is therefore at most
\[
 \Big(\rho^{-3/2}+\frac{\kappa}{2p}\Big)A_I
 +2C\Big(\frac{\kappa}{p}+\frac1K\Big)
 \le A_I+C'\Big(\frac\kappa p+\frac1K\Big).
\]

Now let $\kappa'>p/8$. Crude bounds suffice. Since $K\le\sqrt p/16$ is large, so is $p$. By~\eqref{eq:point} and $D^2\ge\kappa'^2/(\kappa'+p)$, $\reg_R\le11G_{\kappa'}$. If $M\ge1$, equation~\eqref{eq:pointK}, Lemma~\ref{lem:geo}(d) and~\eqref{eq:angleninth} give $\reg_{R_{\kappa'}}\le CP$ and $\reg_{R_c}\le CP$, the latter also at $c=0$ and $|c|=1$ where it vanishes, while $P\le1/(\sqrt{\kappa'}D)\le G_{\kappa'}$. If $M<1$, then $\eta<2\sqrt p$ and $c^2=1-\eta/\kappa'\ge1-16/\sqrt p\ge1/4$, so Lemmas~\ref{lem:crude} and~\ref{lem:weak} bound both regrets by $C/\kappa'$. Finally $p+\kappa'\le9\kappa'$ and $\kappa'>p/8$ give
\[
 \frac{G_{\kappa'}}{G_\kappa}\le\frac{3\kappa^{3/2}}{\kappa'\sqrt p}
 \le24\Big(\frac\kappa p\Big)^{3/2},\qquad
 \frac{1}{\kappa'G_\kappa}\le8\Big(\frac\kappa p\Big)^{3/2}.
\]
In units of $G_\kappa$ all three regrets are thus at most $C\kappa/p$ on these spheres. Since $K^{-1}\le K^{-2/3}$, this proves the upper bound in~\eqref{eq:banderror}.

\paragraph{Lower bounds near the minimum strength.}
The local neighborhoods must be wide enough to make the prior information negligible, and they must fit just above the minimal strength. Take
\[
 W=\min\{K^{1/3},\,\delta K/12\},\qquad \kappa_1=(1+6W/K)\kappa .
\]
Then $6W/K\le\delta/2\le1/4$ and $\kappa_1\le5\kappa/4\le p/8$. For each of the three values $y_0$ in Theorem~\ref{cor:const}, take the square $\mathcal U_W$ centered at
\[
 \tau_0=M_{\kappa_1}\sqrt{y_0},\qquad
 \eta_0=\kappa_1-\tau_0^2 .
\]
Since $y_0\le1$, we have $\eta_0\ge\kappa_1 p/(p+\kappa_1)$ and $M_0\ge3M_{\kappa_1}/4\ge3K/4$. All three squares fit in $\mathcal T$. Indeed $s_0\le2\sqrt{p+\kappa_1}$ and $|\tau_0|,W\le\sqrt{p+\kappa_1}$, so
\[
 |\kappa'-\kappa_1|\le2|\tau_0|W+W^2+Ws_0
 \le5W\sqrt{p+\kappa_1}\le6(W/K)\kappa .
\]
Thus $\kappa\le\kappa'\le(1+12W/K)\kappa\le(1+\delta)\kappa$.

Restricting the set to a square and giving the learner its center can only reduce the minimax regret. The learner still receives the actual value of its extra information at each target. Applying~\eqref{eq:common} with $z=(1+W)/M_0$ gives
\begin{equation}\label{eq:bandlower}
 \frac{\mathfrak R_I}{G_\kappa}
 \ge B_W\,\frac{G_{\kappa_1}}{G_\kappa}\,
 \frac{P_0}{G_{\kappa_1}}\,(\lambda_{I,0}-Cz)_+^2 .
\end{equation}
By Appendix~\ref{app:profiles}, $P_0/G_{\kappa_1}=O(1)$ and $P_{I,0}/G_{\kappa_1}=A_I+O(\kappa/p)$. Also $G_{\kappa_1}/G_\kappa\ge(1+6W/K)^{-3/2}\ge1-9W/K$. Since $\lambda_{I,0}^2=P_{I,0}/P_0$ and $1-B_W\le\pi^2/W^2$, the shortfall from $A_I$ is bounded by a constant times
\[
 \frac{\kappa}{p}+\frac{1+W}{K}+\frac1{W^2}
 \le C\left(\frac{\kappa}{p}+\frac1{K^{2/3}}+\frac1{(\delta K)^2}\right).
\]
Indeed $(1+W)/K\le2K^{-2/3}$ and $W^{-2}$ is the larger of $K^{-2/3}$ and $144(\delta K)^{-2}$. This proves~\eqref{eq:banderror} since each $A_I$ is positive.

\subsection{Revealing the sign of the projection}\label{app:signsharp}

All three constants in Theorem~\ref{cor:const} remain unchanged if the sign of $c$ is given or if we restrict the target set to $c>0$. The upper bounds in~\eqref{eq:banderror} still apply. For the lower bounds it suffices to use squares on which the projection is strictly positive, so the sign is constant.
When neither number is known, the center in Appendix~\ref{app:band} has $y_0=1/2$. When the angle is known, it has $y_0=y_*$. In both cases $\tau_0=M_{\kappa_1}\sqrt{y_0}>W$ for large $K$ because $W\le K^{1/3}$ and $M_{\kappa_1}\ge K$. Thus both squares already lie in $c>0$.

For known strength, keep $W$ and $\kappa_1$ as above and move the center to $\tau_0=2W$, $\eta_0=\kappa_1-4W^2$. Throughout the square $\tau\ge W>0$. The new center has
\[
 y_0=4W^2/M_{\kappa_1}^2\le4K^{-4/3},\qquad
 \frac{P_{\kappa_1,0}}{G_{\kappa_1}}
 =\frac{1}{2(1+y_0)^{3/2}}+O(\kappa/p)
 =\frac12+O(K^{-4/3}+\kappa/p)
\]
by Appendix~\ref{app:profiles}. Here $P_{\kappa_1,0}$ denotes the price for the learner given the strength at this center. The same square inclusion and bound~\eqref{eq:bandlower} apply. Thus the lower bound for known strength comes from positive correlations approaching zero.

\subsection{When the set itself reveals the strength}\label{app:narrow}

Suppose the angle is known and the strengths are confined to $\mathcal S=[\kappa,(1+\delta)\kappa]$. At $\delta=0$ the learner has both numbers. How quickly does the regret approach zero? For $\kappa\le p/16$, $K$ sufficiently large and $0\le\delta\le1/2$, we have, with absolute comparison constants,
\[
 \frac{\mathfrak R_c}{G_\kappa}\asymp\min\{1,(\delta K)^2\}.
\]
Here $\delta K=\delta\kappa/\sqrt{p+\kappa}$ compares the width of the allowed range with the scale of the standard deviation $\sqrt{2d+4\kappa}$ of $\|X\|^2$. At widths comparable to this scale the regret has order $G_\kappa$. A width $o(\sqrt{p+\kappa})$ nearly reveals the strength and reduces the regret to $o(G_\kappa)$.

\paragraph{Lower bound for a narrow interval.}
For $\delta>0$ keep the finite-width factor in~\eqref{eq:bandlower} at $y_0=y_*$. By~\eqref{eq:scaledprices} the central price in units of $G_{\kappa_1}$ is
\[
 \frac{a^2\varpi_0^2y_*}{2(y_*+a^2)^{3/2}(y_*+\sigma_0^2a^2)},
 \qquad a=M_0/M_{\kappa_1}.
\]
It is bounded below by a positive constant because $3/4\le a\le1$, $\varpi_0\ge4/5$ and $\sigma_0^2\le2$. Since $P_0/G_{\kappa_1}$ is bounded above, $\lambda_{c,0}^2=P_{c,0}/P_0$ is bounded below by a positive constant. Thus $z\le C(1+K^{1/3})/K$ and $G_{\kappa_1}/G_\kappa\ge1/2$ make the right side of~\eqref{eq:bandlower} at least a positive constant times $B_W$. Since $W\ge\min\{1,\delta K\}/12$,
\[
 \frac{W^2}{W^2+\pi^2}\ge\frac{\min\{1,(\delta K)^2\}}{1+144\pi^2}.
\]

\begin{samepage}
\paragraph{Upper bound for a narrow interval.}
For $\delta K>1$ the upper bound for $R_c$ in Appendix~\ref{app:band} suffices. Otherwise use the informed direction at the minimal strength $\kappa$ and the actual angle. This choice depends only on known quantities. At $c=0$ or $|c|=1$ it is exact. At interior angles let $\tau,\eta,m,N,\beta$ refer to the actual target of strength $\kappa'$. Write $\varsigma=\sqrt{\kappa/\kappa'}\le1$ and $x=\sqrt\eta\,r$. On the same observation the proposed direction $w_0$ is the normalization of
\[
 \widetilde\beta=(\tau,\sqrt\eta\,A_p(\varsigma x)).
\]
\end{samepage}
Indeed, dividing the informed pair at the strength $\kappa$ by $\varsigma$ leaves its direction unchanged. By~\eqref{eq:bessel}, $A_p$ increases and $A_p(x)/x$ decreases for $x>0$. Thus
\[
 \varsigma\le\frac{A_p(\varsigma x)}{A_p(x)}\le1,
 \qquad \|\widetilde\beta-\beta\|\le(1-\varsigma)m\le\delta m .
\]
For the last step use $1-\varsigma\le t/2$ with $t=\kappa'/\kappa-1\le\delta$. Normalization gives $N\|w_0-q\|\le2\delta m$. By~\eqref{eq:reduction}, $N\ge m$ and~\eqref{eq:first},
\[
 \reg_{w_0}\le\frac{2\delta^2}{\sqrt{\kappa'}}\E\frac{m^2}{N}
 \le\frac{2\delta^2\eta}{\sqrt{\kappa'p}}
 \le 2\delta^2\sqrt{\kappa'/p}\le3(\delta K)^2G_\kappa .
\]
The last inequality uses $\kappa'/\kappa\le3/2$ and $\kappa/p\le1/16$. At $\delta=0$ this rule is informed and the minimax regret is zero by Proposition~\ref{prop:oracle}.

\clearpage
\section{How much can a noisy report add?}\label{app:reports}

Let $I$ denote the strength $\kappa$ or the correlation $c$. Suppose a report is independent of $X$ given $\mu$ and has a known distribution that depends on $\mu$ only through $I(\mu)$. A learner given $I(\mu)$ can draw the report and apply any rule that uses it. Since rules may be randomized, this reproduces the rule's regret at every $\mu$. A learner given the report can also ignore it. Thus on any set $\mathcal A$, minimax regret with the report lies between $\mathfrak R_I(\mathcal A)$ and $\mathfrak R_\emptyset(\mathcal A)$.

\paragraph{Precision in the local linear model.}
Fix a center with $\eta>0$ and evaluate all coefficients there. In the noise coordinates of Section~\ref{sec:hint}, the gradient $g_I=(\partial_\tau I,s\,\partial_\eta I)$ is normal to the level curve of $I$. For a displacement $\delta\in\R^2$ the linearized change in $I$ is $g_I^\top\delta$. The corresponding sample error $g_I^\top Z_*$ has standard deviation $\|g_I\|$ because $Z_*$ has mean zero and identity covariance.
Write $n_I=g_I/\|g_I\|$. In the local model we observe the sample displacement $Z$ and an independent report $L_I$ of the change in $I$, measured in units of the sample standard error,
\[
 Z=\delta+Z_*,\qquad L_I=n_I^\top\delta+\sigma_{\mathrm{rep}}\varepsilon.
\]
Here $\sigma_{\mathrm{rep}}\ge0$ is the known ratio of the two standard errors (report to sample), and $\varepsilon$ is independent of $Z_*$ with mean zero and variance one. The turn depends on $v^\top\delta$. The discrepancy $n_I^\top Z-L_I$ cancels the unknown displacement. Every linear estimator of $v^\top\delta$ that is unbiased for all $\delta$ has the form $v^\top Z-\lambda(n_I^\top Z-L_I)$. Its mean squared error is
\[
 \|v\|^2-2\lambda v^\top n_I+\lambda^2(1+\sigma_{\mathrm{rep}}^2).
\]
The minimizing coefficient is $\lambda=v^\top n_I/(1+\sigma_{\mathrm{rep}}^2)$. Since $(v^\top n_I)^2=\|v\|^2(1-r_I)$ by~\eqref{eq:hintprice}, the fraction of the original error variance left is
\[
 1-\frac{1-r_I}{1+\sigma_{\mathrm{rep}}^2}.
\]
The local price in~\eqref{eq:price} is proportional to this variance. In this linear model, an exact report removes the fraction $1-r_I$ of the price. At $\sigma_{\mathrm{rep}}=1$ the best linear unbiased correction removes $(1-r_I)/2$, half the gain from exact knowledge.

\end{document}